\pdfoutput=1
\ifdefined\XeTeXrevision\let\pdfoutput\undefined\fi
\documentclass[10pt]{article}

\usepackage[letterpaper,left=1.0in,right=1.0in,top=0.80in,bottom=0.80in]{geometry}

\usepackage[utf8]{inputenc}
\usepackage[T1]{fontenc}
\usepackage{microtype}
\usepackage{amsmath,amssymb,amsthm,mathtools}
\usepackage{bm}

\usepackage{booktabs}
\usepackage{multirow}
\usepackage{tabularx}
\usepackage{array}
\usepackage{graphicx}
\usepackage{subcaption}
\usepackage[dvipsnames,table]{xcolor}
\usepackage{pifont}
\usepackage{enumitem}
\usepackage{float}
\usepackage{wrapfig}
\usepackage[compact]{titlesec}
\usepackage[numbers,sort&compress]{natbib}
\usepackage[colorlinks=true,linkcolor=NavyBlue,citecolor=NavyBlue,urlcolor=NavyBlue]{hyperref}
\usepackage[capitalize,noabbrev]{cleveref}

\graphicspath{{figures/}}

\definecolor{NaruaRowTint}{HTML}{EAF1F8}
\definecolor{NaruaStarGold}{HTML}{C99624}

\newcommand{\pp}{\,\text{pp}}
\newcommand{\tool}[1]{\texttt{#1}}
\newcommand{\navrua}{Narua-0}

\title{\vspace{-2.6em}\textbf{\texorpdfstring{\raisebox{-0.12\height}{\includegraphics[height=1.25em]{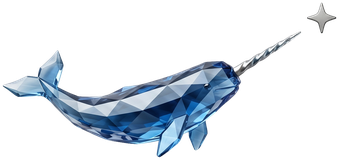}}\hspace{0.25em}}{}Narua-0: An Agentic-Native Model for Embodied Navigation}}

\author{
  Xiao Liu\textsuperscript{1,3},\quad Yifan Du\textsuperscript{2},\quad Yicheng Ma\textsuperscript{1,3},\quad Minghui Jia\textsuperscript{2,$\dagger$},\\
  Jinming Li\textsuperscript{2},\quad Qiwei Xu\textsuperscript{2,$\dagger$},\quad Senhong Huang\textsuperscript{2},\quad Guangxu Zhu\textsuperscript{1,3,$\dagger$}\\
  \textsuperscript{1}EvoVerse Lab at Shenzhen Research Institute of Big Data\\
  \textsuperscript{2}AgiBot \quad \textsuperscript{3}The Chinese University of Hong Kong, Shenzhen
}
\date{\vspace{-2.4em}}

\begin{document}

\vspace*{-2.9em}
\noindent\raisebox{-0.5447\height}{\includegraphics[height=0.42cm]{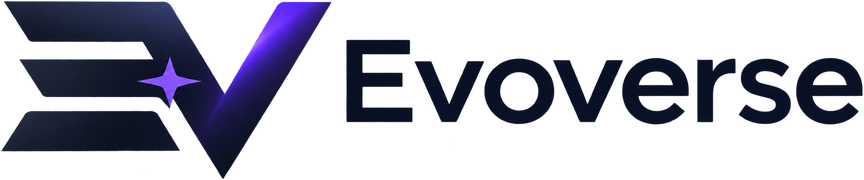}}%
\hspace{0.28cm}{\color{gray!35}\rule[-0.18cm]{0.5pt}{0.36cm}}\hspace{0.28cm}%
\raisebox{-0.3824\height}{\includegraphics[height=0.44cm]{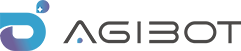}}%
\par\vspace{0.20em}
\noindent{\color{gray!35}\rule{\linewidth}{0.4pt}}\par
\vspace{0.32em}
\begin{center}
  {\LARGE\bfseries\texorpdfstring{\raisebox{-0.12\height}{\includegraphics[height=1.22em]{narua0_title_icon.png}}\hspace{0.25em}}{}Narua-0: An Agentic-Native Model for Embodied Navigation\par}
  \vspace{0.24em}
  {\normalsize Xiao Liu\textsuperscript{1,3},\hspace{0.58em}Yifan Du\textsuperscript{2},\hspace{0.58em}Yicheng Ma\textsuperscript{1,3},\hspace{0.58em}Minghui Jia\textsuperscript{2,$\dagger$},\par}
  \vspace{0.08em}
  {\normalsize Jinming Li\textsuperscript{2},\hspace{0.58em}Qiwei Xu\textsuperscript{2,$\dagger$},\hspace{0.58em}Senhong Huang\textsuperscript{2},\hspace{0.58em}Guangxu Zhu\textsuperscript{1,3,$\dagger$}\par}
  \vspace{0.14em}
  {\small\textsuperscript{1}EvoVerse Lab at Shenzhen Research Institute of Big Data\par}
  \vspace{0.04em}
  {\small\textsuperscript{2}AgiBot\hspace{1.0em}{\color{gray!75}\textperiodcentered}\hspace{1.0em}\textsuperscript{3}The Chinese University of Hong Kong, Shenzhen\par}
  \vspace{0.05em}
  {\footnotesize{\color{black!60}\textsuperscript{$\dagger$}Corresponding authors}\par}
  \vspace{0.10em}
  {\footnotesize\textbf{Code:}\hspace{0.35em}\url{https://github.com/Evoverse-Lab/Narua-0}\par}
\end{center}
\vspace{-0.88em}

\begin{figure}[H]
  \centering
  \includegraphics[width=0.86\linewidth]{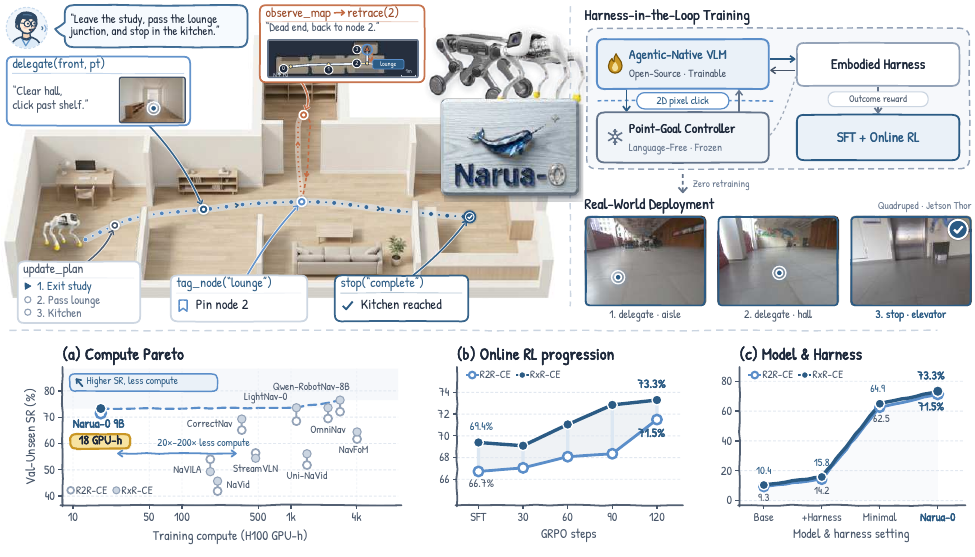}
  \caption{\textbf{Overview of \navrua{}.} Closed-loop navigation inside the embodied harness, post-training with RUFT and online GRPO, and zero-shot real-world deployment. Bottom panels show \textbf{(a)} post-training compute, \textbf{(b)} online RL progress, and \textbf{(c)} model and harness ablation on \texttt{val\_unseen}.}
  \label{fig:teaser}
\end{figure}

\vspace{-0.78em}
\begin{abstract}
Agentic navigation offers a clear path toward general embodied navigation.
Prior systems, however, still rely either on end-to-end vision-language-action (VLA) models trained on millions of samples or on closed frontier models hosted in the cloud that prevent onboard deployment.
We introduce \navrua{}, the first agentic-native navigation model built inside an embodied harness.
Inside this harness, \navrua{} plans, observes, and recovers from errors without remote models or dense action prediction, while remaining compact enough for onboard deployment.
To collect closed-loop supervision over long routes, we propose Autonomous Rollout with Ground-Truth-Guided Recovery (ARGR), which turns failed rollouts into clean trajectories containing realistic errors and recovery steps.
After post-training inside the harness, \navrua{} reaches 71.5\% success on R2R-CE and 73.3\% on RxR-CE from only 4.3k simulation episodes and 18 H100 GPU-hours, lifting the base model from 9.3\% and 10.4\%.
It outperforms zero-shot closed VLM systems and matches or exceeds large VLAs using 20$\times$ to 200$\times$ less training compute.
Trained only in simulation, the frozen model transfers zero-shot to real-world deployment and long-horizon reconstructed scenes.
Compact agentic-native models can therefore generalize across scenes and embodiments with far less data.
\end{abstract}

\section{Introduction}
\label{sec:intro}

Embodied navigation requires an agent to follow natural language instructions over long routes while avoiding obstacles~\cite{krantz2020vlnce}.
End-to-end vision-language-action (VLA) models map visual inputs and instructions directly to low-level actions~\cite{zhang2024navid,zhang2025uninavid,wei2025streamvln,zhang2025navfom,dualvln2026,qwen2026robotnav,wang2026lightnav0,lightorigins2026lightnav05}.
These models achieve strong benchmark results, yet they demand millions of training samples and thousands of GPU-hours while remaining tied to specific robot embodiments.

Agentic navigation systems harness vision-language models (VLMs) and their broad world knowledge to plan over long horizons~\cite{zhou2024navgpt,chen2024mapgpt,long2024instructnav,li2026agenticnav,liu2026hamvln,chen2026harnessvln,xiao2026tern,correctnav2025,zhou2026navgpt3,wang2026arbitervln,yang2026loopvln}.
Strong results, however, come mainly from closed frontier models or from an external reasoner placed above a large VLA policy, so remote latency blocks onboard deployment while VLAs demand large corpora.
General VLMs still cannot navigate reliably on continuous benchmarks.

\begin{figure}[t]
  \centering
  \includegraphics[width=\linewidth]{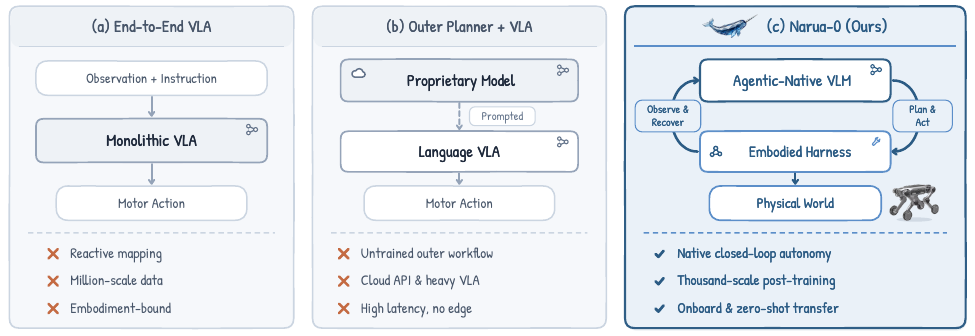}
  \caption{\textbf{Continuous navigation paradigms.} Comparison of end-to-end VLAs, prompted outer planners, and \navrua{} operating inside an embodied harness.}
  \label{fig:paradigm_compare}
\end{figure}

We show that a compact VLM can become agentic-native through post-training: reasoning inside an embodied harness and running onboard without remote model calls.
We introduce \navrua{}, the first agentic-native navigation model designed with an embodied harness (Figure~\ref{fig:teaser}).
Inside the harness, \navrua{} handles instruction grounding, spatial memory, and error recovery while sending local motion targets to a separate locomotion controller.
Because every step flows through one shared harness interface, the same weights transfer across simulation and real robots (Figure~\ref{fig:paradigm_compare}).

Long-horizon agentic post-training faces a clear data challenge.
Offline oracle trajectories contain no errors, so the VLM never learns recovery after a wrong turn, while rejection filtering over unguided rollouts~\cite{guo2026fastrua} breaks down over long routes because early errors block the goal.
We propose Autonomous Rollout with Ground-Truth-Guided Recovery (ARGR).
During collection, an expert navigates autonomously inside the harness and receives short-term guidance only when it drifts off route, stalls, or misses the stop.
ARGR removes these guidance cues before training, yielding compact closed-loop trajectories that preserve realistic errors and recovery steps.

With ARGR data, we train the VLM inside the harness using supervised fine-tuning and online RL, finishing in 18 H100 GPU-hours from 4.3k simulation episodes.
It runs solely from simulation training.
Yet \navrua{} transfers zero-shot to real robots and long-horizon reconstructed scenes.

Our main contributions are as follows:
\begin{itemize}[leftmargin=1.4em,itemsep=0.18em,topsep=0.25em]
  \item \textbf{Agentic-native navigation model and embodied harness.} We introduce \navrua{}, the first agentic-native navigation model built with an embodied harness, which runs onboard real hardware without closed cloud models (Sections~\ref{sec:model} and~\ref{sec:harness}).
  \item \textbf{Efficient training and zero-shot transfer.} From 4.3k simulation episodes and 18 H100 GPU-hours, \navrua{} raises the base model from 9.3\%/10.4\% to 71.5\% SR on R2R-CE and 73.3\% SR on RxR-CE, matching or exceeding large VLAs with 20$\times$ to 200$\times$ less compute. Trained only in simulation, it transfers zero-shot to real robots and long-horizon reconstructed scenes (Sections~\ref{sec:exp_main} and~\ref{sec:exp_deploy}).
  \item \textbf{Closed-loop data generation (ARGR).} We propose ARGR, a closed-loop method that converts failed rollouts into compact trajectories containing errors and recovery steps (Section~\ref{sec:post_data}).
\end{itemize}

\section{Related Work}
\label{sec:related}

\begin{figure}[t]
  \centering
  \includegraphics[width=\linewidth]{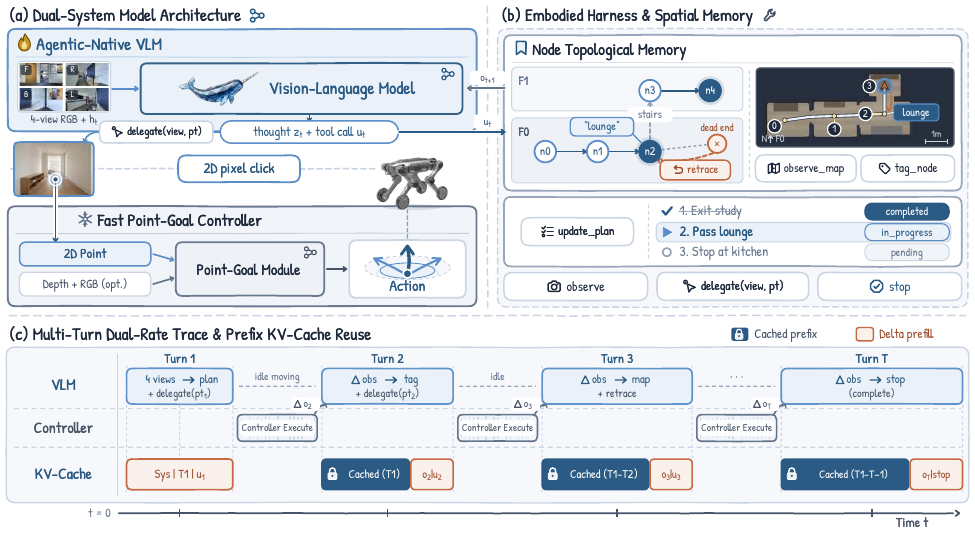}
  \caption{\textbf{\navrua{} architecture and runtime.} (a) Agentic-native VLM with a frozen point-goal controller. (b) Embodied harness tools and topological memory. (c) Append-only multi-turn context with prefix caching.}
  \label{fig:architecture}
\end{figure}

\subsection{Embodied Navigation}
\label{sec:related_vln}

Early vision-and-language navigation (VLN) benchmarks defined navigation over discrete panoramic graphs~\cite{anderson2018r2r,ku2020rxr}, where topological planners solved most tasks~\cite{chen2022duet,an2023bevbert,wang2023gridmm,wang2023scalevln}.
Continuous navigation (VLN-CE) removed predefined graphs and added collisions, partial views, and continuous motion~\cite{krantz2020vlnce}, which hierarchical methods bridged by linking waypoint planners~\cite{an2024etpnav,wang2024hnr} to local obstacle-avoidance controllers.
End-to-end policies map views and instructions directly to actions, spanning video VLAs~\cite{zhang2024navid,zhang2025uninavid,wei2025streamvln}, command models~\cite{cheng2025navila,omninav2026}, and larger foundation policies such as NavFoM~\cite{zhang2025navfom}, DualVLN~\cite{dualvln2026}, Efficient-VLN~\cite{zheng2025efficientvln}, and LightNav~\cite{wang2026lightnav0,lightorigins2026lightnav05}.
These policies score well on benchmarks.
Yet they need millions of samples and stay tied to specific embodiments.

Our design builds on visual target representations and local controllers without language input.
Point trackers~\cite{doersch2023tapir,karaev2024cotracker} and spatial grounding VLMs~\cite{nasiriany2024pivot,deitke2025molmo,yuan2025embodiedr1} localize targets in image coordinates, while flow and trace policies~\cite{bharadhwaj2024track2act,xu2024im2flow2act,zheng2024tracevla} confirm that visual points transfer well across tasks.
Visual and metric point-goal policies avoid obstacles from onboard sensors without reading instructions~\cite{shah2023vint,sridhar2024nomad,cai2025navdp}.
\navrua{} connects a VLM to such a controller and separates long-horizon reasoning from local locomotion.

\subsection{Agentic Navigation}
\label{sec:related_agentic}

Zero-shot agents prompt closed frontier VLMs over discrete graphs~\cite{zhou2024navgpt,chen2024mapgpt,long2024discussnav,yu2023conavgpt}, often adding structured reasoning or memory~\cite{lin2025navcot,zhan2024mcgpt}, or deploy them directly in continuous scenes~\cite{long2024instructnav,chen2025aoplanner,yuan2025opennav,zhang2025mapnav}.
Aligned discrete models such as NavGPT-2~\cite{zhou2024navgpt2} still rely on fixed graph actions.
Recent continuous frameworks expose perception and motion tools~\cite{liu2026hamvln,chen2026harnessvln,lange2025arna,zhang2026supernav} or pair frontier VLMs with external planners~\cite{li2026agenticnav,xiao2026tern,wang2026scoutnav,zhang2026agenticjevnav}, whereas AgentVLN~\cite{xin2026agentvln} applies offline supervised fine-tuning over a 3D topological graph.

Other systems place a separate reasoner above a learned navigation policy through feedback loops~\cite{correctnav2025,yang2026loopvln} or test-time verification and recovery~\cite{wang2026arbitervln,guo2026awarevln,wang2026reflectvln}.
Qwen-RobotNav~\cite{qwen2026robotnav} and NavGPT-3~\cite{zhou2026navgpt3} combine hierarchical reasoning with VLA backbones trained on 16M to 20M samples, whereas \navrua{} trains a compact VLM inside an embodied harness from 4.3k ARGR episodes and online RL.
It needs no cloud models.

\subsection{Agentic Post-Training}
\label{sec:related_post_training}

Group-relative RL has improved multi-turn reasoning~\cite{shao2024deepseekmath,deepseek2025r1,yu2025dapo,liu2025drgrpo}, agentic VLMs~\cite{wang2025ragen,shen2025vlmr1}, and embodied control~\cite{guo2025irevla,li2025simplevlarl}.
In navigation, per-step RL faces hard credit assignment over long routes~\cite{qi2025vlnr1,zhang2025activevln}.
Waypoint and 3D agents therefore add specialized action heads~\cite{etpr1_2025,jopvln2026,liu2025navr1} or fall back on offline supervision~\cite{xin2026agentvln}.

We build on robot-use agents (RUAs) developed for manipulation~\cite{chu2026openrua,tang2026pear,guo2026fastrua,yuan2026unirobotagent,qian2026specrua,zhan2026unifiedrua} and mobile manipulation~\cite{song2026mobilerua}.
PEAR~\cite{tang2026pear} shows that a reasoning model can learn robot control through simulation RL, while Fast-RUA~\cite{guo2026fastrua} pairs expert supervised fine-tuning with RL on manipulation tasks.
Long-horizon navigation presents a harder failure mode.
Unguided rollouts rarely recover from early errors, so \navrua{} trains inside an embodied harness with ARGR recovery data and online RL.

\section{Agentic-Native Model}
\label{sec:model}

\navrua{} combines an agentic-native VLM with a frozen point-goal controller (Figure~\ref{fig:architecture}).
It runs inside our embodied harness to ground instructions, maintain spatial memory, and recover from errors, while the controller handles local locomotion and obstacle avoidance without language input.
Because every interaction passes through the harness, the same VLM weights run in simulation and on real robots.

\subsection{Agentic-Native VLM}
\label{sec:planner}

We initialize the VLM from Qwen3.5-9B.
We keep its pretrained vision encoder, tokenizer, and native tool call format unchanged so visual grounding stays intact as the model learns tool use during post-training.

At episode start, the harness initializes the context $h_1$ with the instruction, tool descriptions, and initial camera views.
Let $s_t$ denote the joint state of the environment and harness memory at turn $t$.
Given the active context $C(h_t)$, the VLM $\pi_\theta$ outputs a response $y_t = (z_t, u_t)$ with a brief thought $z_t$ and a structured tool call $u_t$, which the harness $\mathcal{H}$ runs to return compact feedback $o_{t+1}$:
\begin{equation}
  y_t = (z_t, u_t) \sim \pi_\theta\!\bigl(\cdot \mid C(h_t)\bigr), \quad
  (s_{t+1}, o_{t+1}) \leftarrow \mathcal{H}(s_t, u_t), \quad
  h_{t+1} = \mathrm{Update}(h_t, y_t, o_{t+1}).
  \label{eq:agent_loop}
\end{equation}
The episode ends when the VLM calls \tool{stop}.

Each movement turn covers multiple low-level control steps.
To stay fast over long routes, $\mathrm{Update}$ keeps earlier turns unchanged so the runtime can reuse the cached prefix (Figure~\ref{fig:architecture}c).
For long episodes, $C(h_t)$ retains the full text log while the harness maintains a bounded visual history (Appendix~\ref{app:realworld}).

\subsection{Fast Point-Goal Controller}
\label{sec:controller}

To connect planning with continuous motion, the VLM selects a camera view $v$ and a normalized 2D floor pixel $p \in [0, 1]^2$:
\begin{equation}
  w = \mathcal{P}(v, p, D_v) \in \mathbb{R}^3, \qquad
  a_\tau = \phi_{\text{ctrl}}\!\left(x_\tau, \Delta q_\tau, w\right), \quad \tau = 1, \dots, K,
  \label{eq:controller_io}
\end{equation}
Here $\mathcal{P}$ projects $p$ with the onboard depth map $D_v$ into a local 3D target $w$, and the frozen controller $\phi_{\text{ctrl}}$ maps onboard sensor input $x_\tau$, relative odometry $\Delta q_\tau$, and $w$ to action $a_\tau$ over $K$ control steps.
After motion ends, the harness returns status, displacement, and updated views.

The controller never reads language and takes only $(v, p)$ as input.
The VLM therefore stays independent of the low-level locomotion controller, avoids direct metric prediction by pointing in image space, and groups many control steps into one turn.
We can also replace the controller without retraining the VLM to support fast simulation training and lightweight onboard deployment (Appendices~\ref{app:controllers} and~\ref{app:realworld}).

\section{Embodied Navigation Harness}
\label{sec:harness}

Complex robot APIs create large action spaces, lengthen prompts, and slow learning over long horizons~\cite{li2026agenticnav,chu2026openrua,guo2026fastrua,wang2026scoutnav}.
We design a compact embodied harness $\mathcal{H}$ centered on a persistent topological graph memory.
Instead of relying on the VLM context alone, the harness keeps an explicit topological graph that supports map recall, reliable recovery, and closed-loop data collection.

\begin{table}[t]
  \centering
  \caption{\textbf{Tools in the embodied navigation harness.} All tools rely solely on onboard sensors and relative odometry.}
  \label{tab:seven_tools}
  \scriptsize
  \setlength{\tabcolsep}{4.8pt}
  \renewcommand{\arraystretch}{1.08}
  \begin{tabularx}{\linewidth}{>{\bfseries\raggedright\arraybackslash}p{2.65cm} >{\raggedright\arraybackslash}p{2.85cm} >{\raggedright\arraybackslash}X}
    \toprule
    Role & Tool & Description \\
    \midrule
    Route Planning & \tool{update\_plan} & Maintain a short sub-task list with status \texttt{pending}, \texttt{in\_progress}, or \texttt{completed}. \\
    Active Perception & \tool{observe} & Capture requested RGB views. Turn~1 attaches all four views. \\
    Local Motion & \tool{delegate} & Send a camera view and 2D floor \texttt{point} to the frozen controller and return status and updated views. \\
    Spatial Memory & \tool{observe\_map} & Render a top-down map of visited poses from onboard RGB-D and odometry. \\
    Landmark Labels & \tool{tag\_node} & Attach a short persistent label to the current node for future map views. \\
    Loop Recovery & \tool{retrace} & Replay recorded odometry poses back to a visited node. \\
    Episode Termination & \tool{stop} & End the episode as \texttt{complete} or \texttt{abort} with a short visual reason. \\
    \bottomrule
  \end{tabularx}
\end{table}

\begin{figure}[t]
  \centering
  \includegraphics[width=\linewidth]{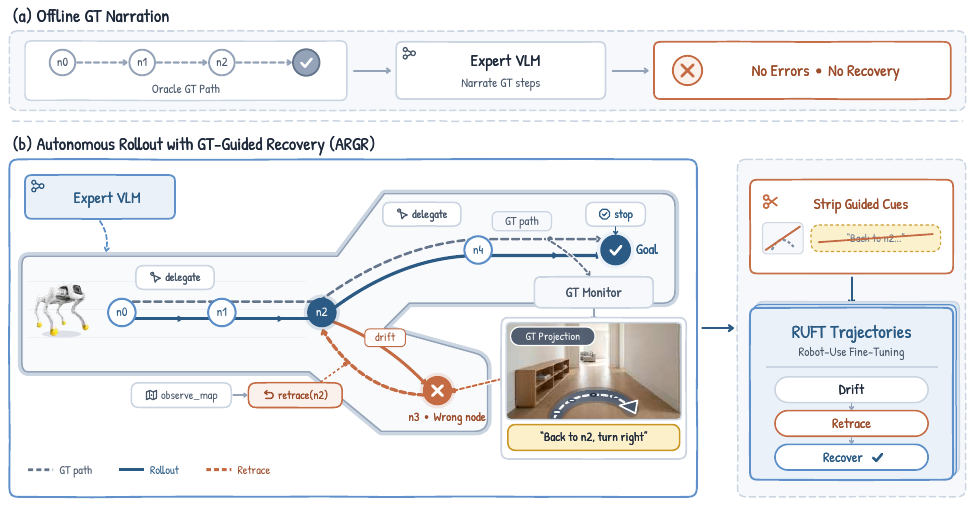}
  \caption{\textbf{ARGR closed-loop data collection.} (a) Offline oracle paths without recovery. (b) Autonomous rollouts with short-term guided recovery removed before export.}
  \label{fig:data_collection}
\end{figure}

\subsection{Topological Node Memory}
\label{sec:node_memory}

The raw VLM context scales poorly over long navigation routes.
Many camera frames strain memory and reduce focus, while raw odometry numbers remain difficult for a VLM to reason over spatially.
After a wrong turn, the VLM often collides or gets lost when it backtracks from visual history alone.

The harness builds a dynamic topological graph $G_t = (V_t, E_t)$ online from onboard RGB-D views and relative odometry.
Each node $v_i = (p_i, z_i, l_i) \in V_t$ stores a relative pose $p_i$, a relative height $z_i$ that separates floors, and an optional semantic label $l_i$, while each edge $e_{ij} \in E_t$ records the traversable odometry path between two nodes.

This graph memory supports three core capabilities:
\begin{itemize}[leftmargin=1.4em,itemsep=0.18em,topsep=0.25em]
  \item \textbf{Semantic memory on request.} Routine responses omit raw coordinate tables to keep the context compact, so the VLM attaches key landmarks to nodes and inspects a local top-down map of $G_t$ only when needed.
  \item \textbf{Reliable graph recovery.} Discrete nodes turn error recovery into a simple graph operation. After finding a visited node on the map, the VLM replays recorded edges back to that node without accumulated error.
  \item \textbf{Closed-loop data collection.} The same topological graph also supports ARGR (Section~\ref{sec:post_data}), because tracking visited nodes lets the monitor detect route deviations and guide recovery back to a junction.
\end{itemize}

\subsection{Tool Design Around Topological Memory}
\label{sec:tool_design}

Built around $G_t$, the harness exposes a compact set of tools grouped into three roles (Table~\ref{tab:seven_tools}; full format in Appendix~\ref{app:schemas}):
\begin{itemize}[leftmargin=1.4em,itemsep=0.18em,topsep=0.25em]
  \item \textbf{Exploration and grounding.} The VLM tracks sub-tasks via \tool{update\_plan} and ends with \tool{stop} after checking target landmarks. During navigation, it calls \tool{delegate} to send a local target to the controller and receive updated views plus relative height cues on floor changes (Appendix~\ref{app:spatial}), or calls \tool{observe} for extra views.
  \item \textbf{Memory read and write.} It calls \tool{tag\_node} to attach a persistent label $l_i$ to the current node, and calls \tool{observe\_map} to render a top-down map of the current floor in $G_t$ so overlapping corridors stay clear.
  \item \textbf{Graph recovery.} After a dead-end or missed turn, the VLM checks its map and calls \tool{retrace} to replay recorded odometry poses along $E_t$ back to an earlier node $v_i$.
\end{itemize}

Simulation and real-world deployment share this exact tool interface and graph memory, differing only in sensor inputs, odometry sources, and the local controller (Appendix~\ref{app:realworld}).
The trained VLM therefore transfers without changing its prompts or tool format.

\section{Post-Training Inside the Harness}
\label{sec:post_training}

\begin{figure}[t]
  \centering
  \includegraphics[width=\linewidth]{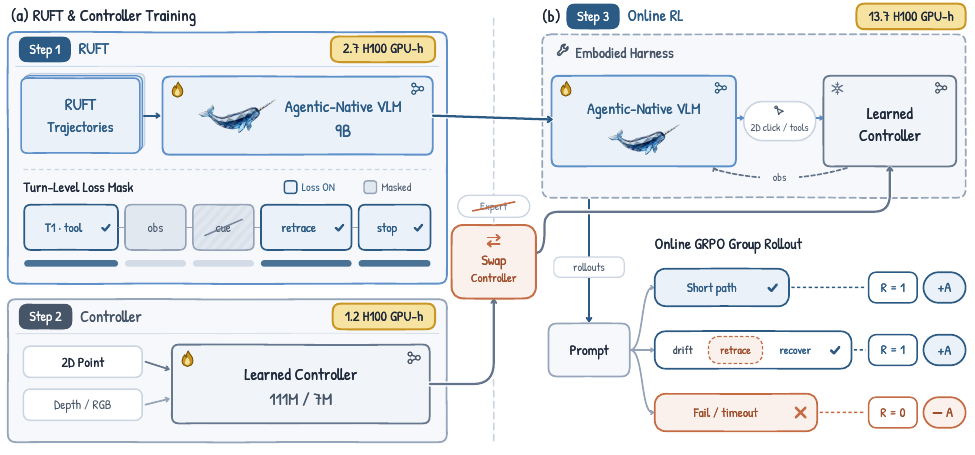}
  \caption{\textbf{Post-training pipeline.} (a) Turn-masked RUFT on ARGR trajectories alongside separate controller training. (b) Online GRPO inside the harness with the learned controller.}
  \label{fig:training}
\end{figure}

General VLMs struggle to stop accurately, pass through doors, and recover from wrong turns in continuous scenes~\cite{li2026agenticnav,chen2026harnessvln,xiao2026tern}.
We train the VLM inside the harness $\mathcal{H}$ in three stages (Figure~\ref{fig:training}): ARGR data collection, supervised fine-tuning (RUFT) alongside separate controller training, and online RL against the learned controller.

\subsection{Autonomous Rollout with GT-Guided Recovery (ARGR)}
\label{sec:post_data}

Data collection for long-horizon navigation faces two key challenges.
Offline oracle trajectories contain no errors, so the VLM never learns how to recover after a wrong turn.
Rejection filtering over unguided rollouts~\cite{guo2026fastrua} breaks down over long indoor routes because early errors block goal completion.

ARGR solves both challenges inside the harness (Figure~\ref{fig:data_collection}).
Along the route, an expert VLM navigates autonomously with harness tools and no ground-truth input.
A monitor flags clear failure states when the expert deviates from the route, stalls repeatedly, or misses the stop zone, and only then does ARGR provide a ground-truth path projected onto the floor with brief directional guidance.
The expert uses this cue to check the map or backtrack, recovers, and resumes autonomous control.
Before export, ARGR removes all short-term guidance images and text, producing clean closed-loop trajectories with realistic errors and recovery steps (Appendix~\ref{app:training_details}).

\subsection{RUFT and Controller Training}
\label{sec:post_sft}

We train the VLM and the local controller separately under their own objectives (Figure~\ref{fig:training}a).
For Robot-Use Fine-Tuning (RUFT), we keep the vision encoder frozen and fine-tune the vision-language adapter and LLM parameters on full ARGR episodes to preserve long-horizon context and stopping behavior.

Let $\mathcal{D}$ be the exported ARGR dataset after cue removal.
For each trajectory $\tau \in \mathcal{D}$, let $y_{t,k}$ denote the $k$-th response token at turn $t$, conditioned on prefix $c_{t,k} = (C(h_t), y_{t,<k})$.
A binary mask $m_t \in \{0, 1\}$ equals $1$ on autonomous turns and $0$ on guided recovery turns, observations, and tool feedback.
RUFT minimizes the masked negative log likelihood:
\begin{equation}
  \mathcal{L}_{\mathrm{RUFT}}(\theta) = -\frac{1}{\sum_{\tau \in \mathcal{D}} \sum_{t} m_t |y_t|} \sum_{\tau \in \mathcal{D}} \sum_{t} m_t \sum_{k=1}^{|y_t|} \log \pi_\theta(y_{t,k} \mid c_{t,k}).
  \label{eq:ruft_loss}
\end{equation}
With this mask, RUFT computes gradients only on autonomous turns while keeping recovery states in context.
In parallel, the point-goal controller trains from pixel targets and onboard views without language input, avoiding interference between discrete tool calls and continuous control.

\subsection{Online RL Inside the Harness}
\label{sec:post_rl}

Online RL adapts the RUFT VLM to closed-loop errors such as premature stopping and repeated turns~\cite{xin2026agentvln}.
Before RL, we replace the collection controller inside the harness with the learned controller so training matches test-time execution dynamics (Figure~\ref{fig:training}b).

We optimize the VLM with online Group Relative Policy Optimization (GRPO)~\cite{shao2024deepseekmath,yu2025dapo}.
For each instruction, we sample $G$ full rollouts $\{\tau_1, \dots, \tau_G\}$ inside the harness and assign a binary terminal reward $R_i \in \{0, 1\}$ for task success, with no intermediate reward shaping or KL term.
Direct and recovered trajectories receive $R_i = 1$, while failures and timeouts receive $R_i = 0$.
Following Dr.GRPO~\cite{liu2025drgrpo} and DAPO~\cite{yu2025dapo}, we center advantages within each group without variance scaling:
\begin{equation}
  A_i = R_i - \bar{R}, \quad \bar{R} = \frac{1}{G} \sum_{j=1}^{G} R_j.
  \label{eq:grpo_adv}
\end{equation}
We discard groups where every rollout succeeds or every rollout fails because their advantages are zero.
Let $\mathcal{T}_i$ index the generated policy tokens of retained trajectory $i$, and let $r_{i,k}(\theta) = \pi_\theta(y_{i,k} \mid c_{i,k}) / \pi_{\theta_{\text{old}}}(y_{i,k} \mid c_{i,k})$ be the probability ratio.
We average the clipped objective over each trajectory before weighting all $N$ retained trajectories equally, which stops long failures from dominating short successful rollouts:
\begin{equation}
  \mathcal{L}_{\mathrm{GRPO}}(\theta) = -\frac{1}{N} \sum_{i=1}^{N} \frac{1}{|\mathcal{T}_i|} \sum_{k \in \mathcal{T}_i} \min\Bigl(r_{i,k}(\theta) A_i, \; \mathrm{clip}\bigl(r_{i,k}(\theta), 1 - \eta_-, 1 + \eta_+\bigr) A_i\Bigr),
  \label{eq:grpo_trajmean}
\end{equation}
where $\eta_-$ and $\eta_+$ are asymmetric clip bounds (Table~\ref{tab:sft_grpo_hparams}).
Timeout rollouts stay inside mixed groups with $R_i = 0$ and penalize redundant loops whenever another rollout in the group succeeds.

\section{Experiments}
\label{sec:experiments}

\subsection{Setup and Main Results}
\label{sec:exp_main}
\label{sec:exp_setup}

We evaluate \navrua{} in Habitat on the full \texttt{val\_unseen} splits of R2R-CE~\cite{krantz2020vlnce,anderson2018r2r} and RxR-CE~\cite{ku2020rxr}.
At test time, the VLM receives four onboard RGB views, depth projection for pixel targets, and relative odometry, with no global coordinates or external path planner.
We report Navigation Error (NE), Oracle Success Rate (OSR), Success Rate (SR), and SPL on R2R-CE, and NE, SR, SPL, and nDTW on RxR-CE.
Because baselines differ in training scale, openness, and planning assumptions~\cite{li2026agenticnav,liu2026hamvln,chen2026harnessvln,xiao2026tern,zhou2026navgpt3,yang2026loopvln}, \Cref{tab:main_frontier} groups them into open-source end-to-end VLAs, iterative/RL methods, and closed API systems, while marking external planners.

\navrua{} delivers strong continuous navigation without large datasets or closed cloud models (\Cref{tab:main_frontier}).
With RUFT alone on 4.3k ARGR episodes, \navrua{} reaches 66.7\% SR on R2R-CE and 69.4\% SR on RxR-CE.
It already surpasses zero-shot closed systems without external planners and six open-source end-to-end VLAs.
Online GRPO lifts performance further to 71.5\% SR on R2R-CE (+4.8\pp) and 73.3\% SR on RxR-CE (+3.9\pp), reducing NE to 3.67\,m and 3.19\,m while matching much larger policies trained on millions of samples.

Among methods without NavMesh pathfinding, \navrua{} ranks \underline{second} on R2R-CE OSR (82.1\%) and RxR-CE NE (3.19\,m), trailing only NavGPT-3 (87.0\%, 1.56\,m), whereas higher-SR systems such as MELIOR-N, Robostral Navigate, and TERN rely on simulator NavMesh pathfinding at evaluation time.
Across full validation, \navrua{} also attains 54.1\% SPL on R2R-CE and 48.2\% SPL with 52.8\% nDTW on RxR-CE under pure binary terminal-success RL.
These results confirm that a compact agentic-native VLM rivals large VLAs and closed API systems with far less data and compute.

\newpage
\begin{table}[!t]
  \centering
  \caption{\textbf{Main results on R2R-CE and RxR-CE \texttt{val\_unseen}.} \textbf{Best} and \underline{second-best} per column are highlighted. $\P$ preprint, $\S$ closed API. NavMesh indicates whether evaluation uses simulator navigation-mesh pathfinding.}
  \label{tab:main_frontier}
  \scriptsize
  \setlength{\tabcolsep}{3.4pt}
  \renewcommand{\arraystretch}{0.98}
  \setlength{\aboverulesep}{0.25ex}
  \setlength{\belowrulesep}{0.30ex}
  \resizebox{\linewidth}{!}{%
  \begin{tabular}{@{}lr@{\hspace{8pt}}lcrrrrrrrr@{}}
    \toprule
    & & & & \multicolumn{4}{c}{\textbf{R2R-CE \texttt{val\_unseen}}} & \multicolumn{4}{c}{\textbf{RxR-CE \texttt{val\_unseen}}} \\
    \cmidrule(lr){5-8}\cmidrule(lr){9-12}
    Method & Data & Model & NavMesh & NE$\downarrow$ & OSR$\uparrow$ & SR$\uparrow$ & SPL$\uparrow$ & NE$\downarrow$ & SR$\uparrow$ & SPL$\uparrow$ & nDTW$\uparrow$ \\
    \midrule
    \multicolumn{12}{@{}l}{\textit{Open-Source End-to-End VLAs}} \\
    NaVid~\cite{zhang2024navid} & 510K & 7B & \textcolor{black!35}{\ding{55}} & 5.65 & 49.2 & 41.9 & 36.5 & 5.72 & 45.7 & 38.2 & --- \\
    Uni-NaVid~\cite{zhang2025uninavid} & 3.6M & 7B & \textcolor{black!35}{\ding{55}} & 4.96 & 57.4 & 51.8 & 47.7 & 5.67 & 56.1 & 44.5 & --- \\
    NaVILA~\cite{cheng2025navila} & 13.1M & 8B & \textcolor{black!35}{\ding{55}} & 5.22 & 62.5 & 54.0 & 49.0 & 6.77 & 49.3 & 44.0 & 58.8 \\
    StreamVLN~\cite{wei2025streamvln} & 990K & 7B & \textcolor{black!35}{\ding{55}} & 4.90 & 63.6 & 56.4 & 50.2 & 5.65 & 54.4 & 45.4 & 63.7 \\
    JanusVLN~\cite{zeng2025janusvln} & 10.7M & 7B & \textcolor{black!35}{\ding{55}} & 4.78 & 65.2 & 60.5 & 56.8 & 6.06 & 56.2 & 47.5 & 62.1 \\
    NavFoM~\cite{zhang2025navfom} & 8M & 7B & \textcolor{black!35}{\ding{55}} & 4.61 & 72.1 & 61.7 & 55.3 & 4.74 & 64.4 & 56.2 & 65.8 \\
    DualVLN/InternVLA-N1~\cite{dualvln2026} & 240K+ & 7B & \textcolor{black!35}{\ding{55}} & 4.05 & 70.7 & 64.3 & 58.5 & 4.58 & 61.4 & 51.8 & 70.0 \\
    Qwen-RobotNav-4B$^\P$~\cite{qwen2026robotnav} & 15.6M & 4B & \textcolor{black!35}{\ding{55}} & 3.80 & 77.2 & 69.5 & 63.6 & 3.80 & 75.2 & 65.0 & 71.9 \\
    Qwen-RobotNav-8B$^\P$~\cite{qwen2026robotnav} & 15.6M & 8B & \textcolor{black!35}{\ding{55}} & 3.53 & 78.5 & 72.1 & 66.6 & 3.58 & 76.5 & 65.7 & 72.5 \\
    LightNav-0$^\P$~\cite{wang2026lightnav0} & 742K+ & 4B & \textcolor{black!35}{\ding{55}} & 3.91 & 73.7 & 68.5 & 62.8 & 3.66 & 73.6 & 64.5 & 67.4 \\
    MELIOR-A$^\P$~\cite{huang2026xnav} & 6.3M & 8B & \textcolor{black!35}{\ding{55}} & 3.86 & 72.3 & 66.1 & 59.3 & 4.33 & 64.3 & 53.5 & 70.1 \\
    MELIOR-N$^\P$~\cite{huang2026xnav} & 6.3M & 4B & \ding{51} & \underline{3.11} & 78.1 & 75.5 & \underline{73.4} & 3.72 & 74.4 & 68.6 & 77.9 \\
    Robostral Navigate$^\P$~\cite{majumdar2026robostral} & 2.4M & 8B & \ding{51} & 3.20 & 81.3 & 77.4 & \textbf{74.2} & 3.47 & 75.1 & \underline{68.7} & --- \\
    \midrule
    \multicolumn{12}{@{}l}{\textit{Open-Source Iterative / RL Navigation}} \\
    CorrectNav~\cite{correctnav2025} & 2.1M & 7B & \textcolor{black!35}{\ding{55}} & 4.24 & 67.5 & 65.1 & 62.3 & 4.09 & 69.3 & 63.3 & 75.2 \\
    Nav-R1$^\P$~\cite{liu2025navr1} & 110K & 7B & \textcolor{black!35}{\ding{55}} & 3.86 & 74.1 & 72.5 & 68.8 & 3.98 & 71.3 & 66.3 & \textbf{79.4} \\
    \midrule
    \multicolumn{12}{@{}l}{\textit{Closed API Systems}} \\
    HAM-VLN$^{\P\S}$~\cite{liu2026hamvln} & Zero-shot & Gemini-3.1-Pro+35B & \textcolor{black!35}{\ding{55}} & --- & --- & 61.0 & --- & --- & 52.7 & --- & --- \\
    HarnessVLN$^{\P\S}$~\cite{chen2026harnessvln} & Zero-shot & GPT-5.5 & \textcolor{black!35}{\ding{55}} & --- & --- & 60.8 & --- & --- & 53.9 & --- & --- \\
    TERN$^{\P\S}$~\cite{xiao2026tern} & Zero-shot & GPT-6.1-Sol & \ding{51} & --- & --- & \textbf{87.8} & --- & --- & \textbf{93.9} & --- & --- \\
    NavGPT-3$^{\P\S}$~\cite{zhou2026navgpt3} & 19.3M & GPT-6-Astra+8B & \textcolor{black!35}{\ding{55}} & \textbf{2.18} & \textbf{87.0} & \underline{81.5} & 70.4 & \textbf{1.56} & \underline{90.4} & \textbf{74.3} & \underline{78.5} \\
    \midrule
    \multicolumn{12}{@{}l}{\textit{Agentic-Native (Ours)}} \\
    \rowcolor{NaruaRowTint}\navrua{} 9B RUFT & \textcolor{NaruaStarGold}{\ding{72}}\,4.3K & 9B & \textcolor{black!35}{\ding{55}} & 4.11 & 79.9 & 66.7 & 50.0 & 3.92 & 69.4 & 45.1 & 50.0 \\
    \rowcolor{NaruaRowTint}\textbf{\navrua{} 9B} & \textcolor{NaruaStarGold}{\ding{72}}\,4.3K+RL & 9B & \textcolor{black!35}{\ding{55}} & 3.67 & \underline{82.1} & 71.5 & 54.1 & \underline{3.19} & 73.3 & 48.2 & 52.8 \\
    \bottomrule
  \end{tabular}%
  }
\end{table}

\subsection{Ablation Study and Efficiency}
\label{sec:exp_scaling}

\paragraph{Effectiveness of the embodied harness.}
\begin{wraptable}{r}{0.49\linewidth}
  \vspace{-1pt}
  \centering
  \caption{\textbf{Harness tool ablation.} Frozen \navrua{} 9B evaluated with tool groups removed; $\Delta$ denotes Dual mean SR change relative to the full harness.}
  \label{tab:harness_tool_ablation}
  \scriptsize
  \setlength{\tabcolsep}{5.0pt}
  \renewcommand{\arraystretch}{1.08}
  \setlength{\aboverulesep}{0.22ex}
  \setlength{\belowrulesep}{0.26ex}
  \begin{tabular}{@{}lrrrrrr@{}}
    \toprule
    & \multicolumn{2}{c}{\textbf{R2R-CE}} & \multicolumn{2}{c}{\textbf{RxR-CE}} & \multicolumn{2}{c}{\textbf{Dual}} \\
    \cmidrule(lr){2-3}\cmidrule(lr){4-5}\cmidrule(lr){6-7}
    Variant & SR$\uparrow$ & SPL$\uparrow$ & SR$\uparrow$ & SPL$\uparrow$ & SR$\uparrow$ & $\Delta$ \\
    \midrule
    \rowcolor{NaruaRowTint}\textbf{Full harness} & \textbf{71.5} & \textbf{54.1} & \textbf{73.3} & \textbf{48.2} & \textbf{72.4} & --- \\
    w/o spatial mem. & 66.5 & 51.8 & 69.0 & 46.8 & 67.8 & $-$4.6 \\
    w/o node tagging & 66.0 & 49.7 & 67.0 & 41.4 & 66.5 & $-$5.9 \\
    w/o plan tracking & 57.5 & 40.2 & 61.0 & 35.0 & 59.3 & $-$13.1 \\
    Minimal & 62.5 & 44.3 & 64.9 & 39.5 & 63.7 & $-$8.7 \\
    \bottomrule
  \end{tabular}
  \vspace{-6pt}
\end{wraptable}
In one R2R-CE rollout (\Cref{fig:qualitative}a; \Cref{tab:trace_10747}), the VLM climbs the stairs, records node~5 at the upper landing via \tool{tag\_node}, enters the gym, inspects \tool{observe\_map}, and calls \tool{retrace(6)} to recover before reaching the treadmill.
In \Cref{fig:qualitative}(b)--(c), saved node labels likewise expose overshoots and trigger targeted \tool{retrace} calls instead of repeating loops.
\Cref{fig:teaser}c quantifies this full 2$\times$2 ablation across all 5,508 \texttt{val\_unseen} episodes.
On the base 9B model, moving from the minimal action interface of \tool{delegate} and \tool{stop} to the full embodied harness raises SR from 9.3\%/10.4\% to 14.2\%/15.8\%, a Dual mean gain of +5.2\pp{} from 9.8\% to 15.0\%.
With the same post-trained \navrua{} weights, the minimal action interface reaches 62.5\%/64.9\% SR and 63.7\% Dual mean, whereas the full harness reaches 71.5\%/73.3\% SR and 72.4\% Dual mean, delivering a +8.7\pp{} Dual mean gain and +3.5\pp{} super-linear synergy beyond the additive effect.
Notably, Oracle SR stays nearly unchanged between the minimal interface and full harness at 82.8\% versus 82.9\%, while Dual SR rises by 8.7\pp{} and SPL climbs from 41.9 to 51.2, showing that spatial memory and recovery tools convert near-misses into completed routes.
\Cref{tab:harness_tool_ablation} isolates each tool group under the same frozen \navrua{} checkpoint.
Removing \tool{update\_plan} triggers the steepest degradation, dropping Dual mean SR by 13.1\pp{} to 59.3\%, below even the minimal action interface at 63.7\%.
Without an explicit progress anchor, leaving map inspection and retracing active leads to repeated checks and extra backtracking, exposing strong coupling across tools.
Disabling spatial memory or \tool{tag\_node} alone also lowers performance on both benchmarks, hitting longer RxR-CE routes hardest where node labels help track progress and guide recovery.
Together with the 2$\times$2 ablation in \Cref{fig:teaser}c, these findings confirm that the harness's super-linear synergy arises from joint coordination among plan tracking, spatial memory, and recovery primitives rather than any isolated tool.

\paragraph{Effectiveness of RUFT and online RL.}
Both post-training stages contribute distinct gains (\Cref{fig:teaser}b--c).
From zero-shot tool use at 14.2\%/15.8\% SR, RUFT on 4.3k ARGR trajectories brings \navrua{} to 66.7\%/69.4\% SR by teaching structured observation, node labeling, and recovery from realistic errors.
RUFT drives the largest jump.
Online GRPO then raises SR monotonically across updates, adding +4.8/+3.9\pp{} to reach 71.5\%/73.3\%.
Direct interaction inside the harness allows the VLM to refine long-horizon exploration and stopping under real execution dynamics.
RUFT establishes strong closed-loop tool use, while online RL calibrates task completion over full trajectories.

\begin{figure}[t]
  \centering
  \includegraphics[width=\linewidth]{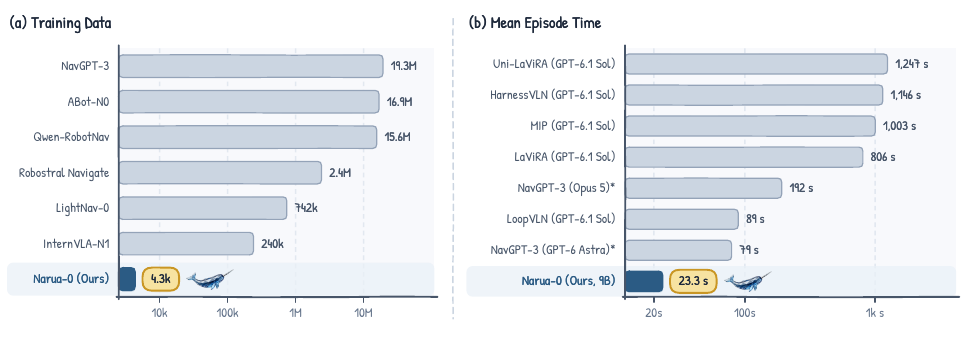}
  \caption{\textbf{Training data scale and mean episode duration.} (a) Reported training data across VLN-CE methods. (b) Mean episode duration across closed-source agentic VLN systems and \navrua{} (\Cref{app:realworld}). Asterisks mark NavGPT-3 inference-only timings excluding network and harness overhead.}
  \label{fig:scaling_latency}
\end{figure}

\paragraph{Compute and inference efficiency.}
Our pipeline keeps both training cost and runtime latency low (\Cref{tab:compute_h100}; \Cref{fig:scaling_latency}).
Full post-training across RUFT, controller training, and online GRPO takes 18 H100 GPU-hours, which is 20$\times$ to 200$\times$ less compute than large-scale VLA baselines, while the 4.3k ARGR dataset is two to three orders of magnitude smaller than published VLN-CE corpora (\Cref{fig:scaling_latency}a).
Under single-GPU streaming inference with prefix caching enabled, \navrua{} averages 0.80\,s per VLM turn (\Cref{fig:kv_cache_ttft}) and 23.3\,s end to end per episode, including 15.8\,s of VLM inference.
Compared with closed-source agentic VLN systems in \Cref{fig:scaling_latency}b (\Cref{app:realworld}), our local 9B model runs 3.4$\times$ to 54$\times$ faster: several times faster than dual-loop systems such as LoopVLN~\cite{yang2026loopvln} and NavGPT-3~\cite{zhou2026navgpt3}, and over an order of magnitude faster than tool-heavy closed-API frameworks such as HarnessVLN~\cite{chen2026harnessvln} and Uni-LaViRA~\cite{ding2026unilavira}, because onboard execution with prefix caching eliminates repeated cloud round-trip latency.

\paragraph{KV-cache prefix reuse.}
Because our append-only context leaves earlier turns unmodified across a rollout, the runtime reuses cached key-value prefixes on every decision step.
As shown in \Cref{fig:kv_cache_ttft}, prefix caching achieves an 87.9\% hit rate and cuts mean TTFT by 4.13$\times$, from 0.91\,s to 0.22\,s.
Beyond 11 turns, TTFT speedup reaches 3.95$\times$, from 1.45\,s down to 0.37\,s, while mean per-turn total latency drops by 1.85$\times$, from 1.49\,s to 0.80\,s.

\subsection{Zero-Shot Transfer and Real-World Deployment}
\label{sec:exp_deploy}

\paragraph{Cross-controller transfer.}
Because the VLM outputs 2D visual target points rather than embodiment-specific motor commands, controller replacement requires no VLM retraining.
We freeze the trained VLM and replace the RGB-D controller with a lightweight depth-based policy (SRU~\cite{yang2025spatially}) running on CPU (\Cref{app:controllers}; \Cref{app:sru_training}).
From forward depth alone, the new controller handles flat layouts and stairs cleanly, showing that navigation reasoning transfers directly across local controllers.

\paragraph{Zero-shot transfer to object-goal navigation.}
We evaluate the frozen VLM and embodied harness zero-shot on Object-Goal Navigation on the MP3D and HM3D v2 validation splits without task-specific semantic maps or ObjectNav fine-tuning.
In \Cref{tab:objectnav_zs}, \navrua{} reaches 37.7\% SR and 16.0\% SPL on MP3D and 60.8\% SR and 29.0\% SPL on HM3D, surpassing prior zero-shot ObjectNav baselines on HM3D and outperforming WMNav~\cite{nie2025wmnav} by +2.7\pp{}.
Although closed-model SuperNav~\cite{zhang2026supernav} attains higher HM3D SR with GPT-5.6 Terra at hundreds of seconds per episode, replacing simulator NavMesh pathfinding with a learned executor drops its SPL to 12.8, less than half of \navrua{}'s 29.0 SPL achieved without NavMesh.
Moreover, its Oracle SR reaches 81.9\% on HM3D and 52.3\% on MP3D, ahead of the terminal success rates of supervised policies such as Uni-NaVid~\cite{zhang2025uninavid} and Qwen-RobotNav~\cite{qwen2026robotnav}.
This gap reflects the tighter stopping geometry of ObjectNav rather than a failure to find the target: in most scenes, the frozen policy locates and approaches the object reliably but halts slightly outside the terminal viewpoint boundary.
Without route instructions to guide exploration, the VLM invokes \tool{observe\_map} in 57\% of HM3D episodes and 61\% of MP3D episodes to track searched areas and guide backtracking, confirming that spatial memory tools transfer directly across navigation tasks.

\begin{table}[!htb]
  \centering
  \begin{minipage}[t]{0.50\linewidth}
    \vspace{0pt}
    \centering
    \captionof{table}{\textbf{Object-goal navigation on MP3D and HM3D.} $\dagger$ Zero-shot transfer without ObjectNav training; $\S$ closed API; Oracle measures entry into the target success region.}
    \label{tab:objectnav_zs}
    \scriptsize
    \setlength{\tabcolsep}{5.6pt}
    \renewcommand{\arraystretch}{1.04}
    \setlength{\aboverulesep}{0.25ex}
    \setlength{\belowrulesep}{0.30ex}
    \begin{tabular}{lrrrr}
      \toprule
      & \multicolumn{2}{c}{\textbf{MP3D}} & \multicolumn{2}{c}{\textbf{HM3D}} \\
      \cmidrule(lr){2-3}\cmidrule(lr){4-5}
      Method & SR$\uparrow$ & SPL$\uparrow$ & SR$\uparrow$ & SPL$\uparrow$ \\
      \midrule
      VoroNav~\cite{wu2024voronav} & --- & --- & 42.0 & 26.0 \\
      VLFM~\cite{yokoyama2024vlfm} & 36.4 & 17.5 & 52.5 & 30.4 \\
      OpenFMNav~\cite{kuang2024openfmnav} & 37.2 & 15.7 & 52.5 & 24.1 \\
      SG-Nav~\cite{yin2024sgnav} & 40.2 & 16.0 & 54.0 & 24.9 \\
      InstructNav~\cite{long2024instructnav} & --- & --- & 58.0 & 20.9 \\
      WMNav~\cite{nie2025wmnav} & 45.4 & 17.2 & 58.1 & 31.2 \\
      Uni-NaVid~\cite{zhang2025uninavid} & --- & --- & 73.7 & 37.1 \\
      Qwen-RobotNav 4B~\cite{qwen2026robotnav} & 52.2 & 16.0 & 75.6 & 30.6 \\
      Qwen-RobotNav 8B~\cite{qwen2026robotnav} & 48.8 & 17.7 & 71.2 & 33.0 \\
      SuperNav (NavMesh)$^\S$~\cite{zhang2026supernav} & --- & --- & 80.3 & 33.4 \\
      SuperNav (Learned)$^\S$~\cite{zhang2026supernav} & --- & --- & 79.0 & 12.8 \\
      \midrule
      \rowcolor{NaruaRowTint}\textbf{\navrua{}}\textsuperscript{$\dagger$} & 37.7 & 16.0 & 60.8 & 29.0 \\
      \rowcolor{NaruaRowTint}\textit{\navrua{} Oracle}\textsuperscript{$\dagger$} & 52.3 & --- & 81.9 & --- \\
      \bottomrule
    \end{tabular}
  \end{minipage}%
  \hfill
  \begin{minipage}[t]{0.47\linewidth}
    \vspace{0pt}
    \centering
    \includegraphics[width=\linewidth]{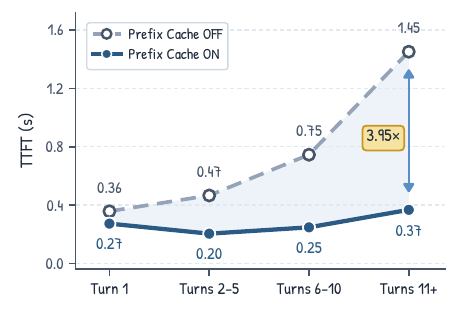}
    \captionof{figure}{\textbf{KV-cache prefix reuse across turn depth.} Mean time to first token with prefix caching disabled versus enabled across multi-turn rollouts.}
    \label{fig:kv_cache_ttft}
  \end{minipage}
\end{table}

\paragraph{Long-horizon reconstructed environments.}
We next evaluate the frozen VLM and embodied harness zero-shot in five unseen outdoor and industrial scenes reconstructed from real spaces (\Cref{tab:reconstructed_routes}; \Cref{app:reconstructed_demos}).
Although trained solely on short indoor episodes, \navrua{} completes all six long-horizon routes, spanning up to 92.6\,m and 43 tool calls, with terminal error below 1\,m and no scene fine-tuning.
Its spatial memory, map recall, and graph recovery generalize far beyond the spatial scale and visual domain of indoor training.

\begin{table}[!htbp]
  \centering
  \caption{\textbf{Zero-shot long-horizon routes in reconstructed environments.} Evaluated with the frozen VLM and harness.}
  \label{tab:reconstructed_routes}
  \scriptsize
  \setlength{\tabcolsep}{6.0pt}
  \renewcommand{\arraystretch}{1.02}
  \begin{tabular}{@{}llrrr@{}}
    \toprule
    Environment & Route & Tool Calls & Distance (m) & NE (m) \\
    \midrule
    Outdoor Plaza & Campus Plaza & 37 & 92.55 & 0.43 \\
    Outdoor Courtyard & Courtyard & 43 & 92.62 & 0.79 \\
    Outdoor Museum & Museum Grounds & 37 & 92.63 & 0.31 \\
    Industrial Substation & Substation $\cdot$ Route 1 & 24 & 48.63 & 0.59 \\
    Industrial Substation & Substation $\cdot$ Route 2 & 21 & 48.33 & 0.72 \\
    Industrial Factory & Factory Floor & 12 & 8.48 & 0.66 \\
    \bottomrule
  \end{tabular}
\end{table}

\begin{figure}[!t]
  \centering
  \includegraphics[width=\linewidth]{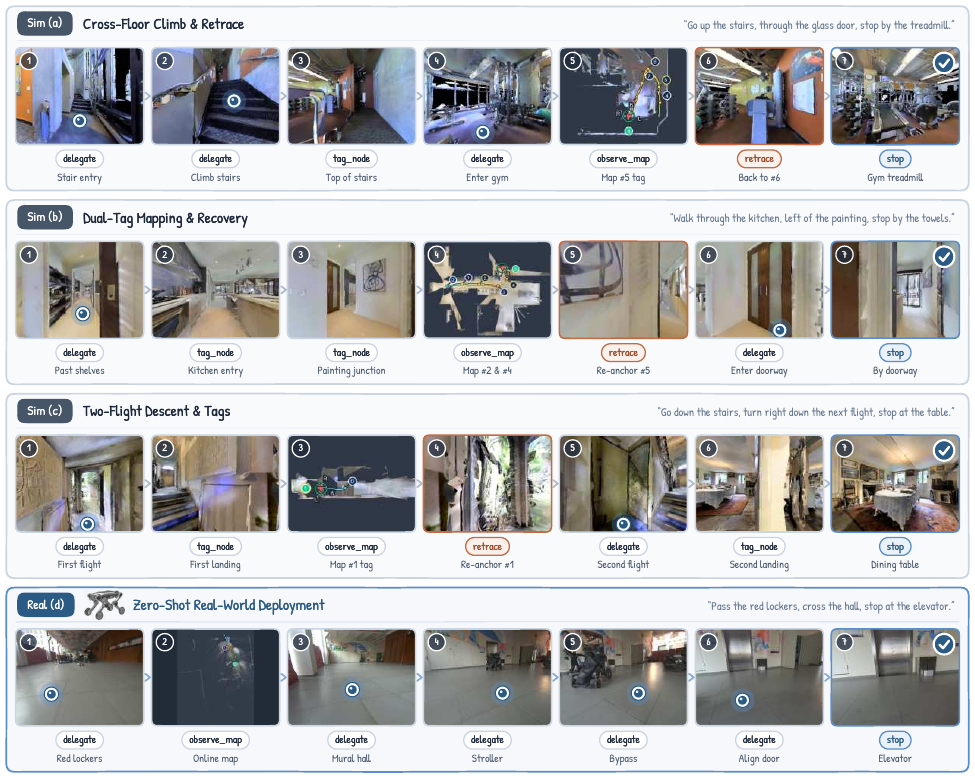}
  \caption{\textbf{Qualitative rollouts.} (a)--(c) Simulation episodes on \texttt{val\_unseen}. (d) Zero-shot real-world deployment. Blue dots mark \tool{delegate} targets and gold rings mark labeled nodes.}
  \label{fig:qualitative}
\end{figure}

\paragraph{Real-world deployment.}
Because the embodied harness and depth-based controller expose the same visual tool interface across simulation and hardware, we deploy the frozen VLM onboard a physical quadruped with no real-world training data (\Cref{app:realworld}).
In \Cref{fig:qualitative}d, \navrua{} builds and checks its top-down map indoors, steers around a stroller and nearby obstacles, aligns with the doorway, and stops cleanly at the target elevator lobby.
Together, these results show that agentic-native post-training turns a compact open-source VLM into a reliable navigator across controllers, scales, and real hardware.

\newpage
\section{Conclusion}
\label{sec:conclusion}

We presented \navrua{}, an agentic-native navigation model built inside an embodied harness with topological memory and a frozen point-goal controller.
Trained with ARGR data inside the harness, \navrua{} reaches 71.5\% SR on R2R-CE and 73.3\% SR on RxR-CE from only 4.3k simulation episodes and 18 H100 GPU-hours, while transferring zero-shot to another local controller, real hardware, and reconstructed scenes.
Compact VLMs can therefore rival large policies with far less data.

\paragraph{Limitations and Future Work.}
First, because the current model keeps thinking enabled at every turn, VLM decision latency remains relatively high even at the second scale; we plan to optimize it with adaptive or asynchronous thinking to reduce real-robot latency.
Second, to validate the effectiveness of our approach, we currently perform only limited training on HM3D; we plan to train on more complex tasks to further improve generalization.
Third, because we follow a clean LLM paradigm, the training context has an upper limit; in future work, we will explore more dynamic, autonomous context compression and context management paradigms to enable \navrua{} to handle ultra-long-horizon tasks. Stay tuned!

\clearpage
{\small
\setlength{\bibsep}{0.6pt plus 0.3pt}
\bibliographystyle{unsrtnat}
\bibliography{references}

@inproceedings{anderson2018r2r,
  title     = {Vision-and-Language Navigation: Interpreting Visually-Grounded Navigation Instructions in Real Environments},
  author    = {Anderson, Peter and Wu, Qi and Teney, Damien and Bruce, Jake and Johnson, Mark and S{\"u}nderhauf, Niko and Reid, Ian and Gould, Stephen and van den Hengel, Anton},
  booktitle = {Proceedings of the IEEE/CVF Conference on Computer Vision and Pattern Recognition (CVPR)},
  year      = {2018}
}

@inproceedings{krantz2020vlnce,
  title     = {Beyond the Nav-Graph: Vision-and-Language Navigation in Continuous Environments},
  author    = {Krantz, Jacob and Wijmans, Erik and Majumdar, Arjun and Batra, Dhruv and Lee, Stefan},
  booktitle = {European Conference on Computer Vision (ECCV)},
  year      = {2020},
  note      = {arXiv:2004.02857}
}

@inproceedings{ku2020rxr,
  title     = {Room-Across-Room: Multilingual Vision-and-Language Navigation with Dense Spatiotemporal Grounding},
  author    = {Ku, Alexander and Anderson, Peter and Patel, Roma and Ie, Eugene and Baldridge, Jason},
  booktitle = {Proceedings of the Conference on Empirical Methods in Natural Language Processing (EMNLP)},
  year      = {2020}
}

@inproceedings{ross2011dagger,
  title     = {A Reduction of Imitation Learning and Structured Prediction to No-Regret Online Learning},
  author    = {Ross, St{\'e}phane and Gordon, Geoffrey and Bagnell, Drew},
  booktitle = {Proceedings of the International Conference on Artificial Intelligence and Statistics (AISTATS)},
  volume    = {15},
  pages     = {627--635},
  year      = {2011}
}

@article{oquab2024dinov2,
  title   = {{DINOv2}: Learning Robust Visual Features without Supervision},
  author  = {Oquab, Maxime and others},
  journal = {Transactions on Machine Learning Research (TMLR)},
  year    = {2024},
  note    = {arXiv:2304.07193}
}

@inproceedings{liu2023rectified,
  title     = {Flow Straight and Fast: Learning to Generate and Transfer Data with Rectified Flow},
  author    = {Liu, Xingchao and Gong, Chengyue and Liu, Qiang},
  booktitle = {International Conference on Learning Representations (ICLR)},
  year      = {2023},
  note      = {arXiv:2209.03003}
}

@inproceedings{chen2022duet,
  title     = {Think Global, Act Local: Dual-scale Graph Transformer for Vision-and-Language Navigation},
  author    = {Chen, Shizhe and others},
  booktitle = {Proceedings of the IEEE/CVF Conference on Computer Vision and Pattern Recognition (CVPR)},
  year      = {2022},
  note      = {arXiv:2202.11742}
}

@inproceedings{an2023bevbert,
  title     = {{BEVBert}: Multimodal Map Pre-training for Language-guided Navigation},
  author    = {An, Dong and others},
  booktitle = {Proceedings of the IEEE/CVF International Conference on Computer Vision (ICCV)},
  year      = {2023},
  note      = {arXiv:2212.04385}
}

@inproceedings{wang2023gridmm,
  title     = {{GridMM}: Grid Memory Map for Vision-and-Language Navigation},
  author    = {Wang, Zihan and others},
  booktitle = {Proceedings of the IEEE/CVF International Conference on Computer Vision (ICCV)},
  year      = {2023},
  note      = {arXiv:2307.12907}
}

@inproceedings{wang2023scalevln,
  title     = {Scaling Data Generation in Vision-and-Language Navigation},
  author    = {Wang, Zun and others},
  booktitle = {Proceedings of the IEEE/CVF International Conference on Computer Vision (ICCV)},
  year      = {2023},
  note      = {arXiv:2307.15644}
}

@article{an2024etpnav,
  title   = {{ETPNav}: Evolving Topological Planning for Vision-Language Navigation in Continuous Environments},
  author  = {An, Dong and others},
  journal = {IEEE Transactions on Pattern Analysis and Machine Intelligence (TPAMI)},
  volume  = {47},
  number  = {7},
  pages   = {5130--5145},
  year    = {2025},
  note    = {Early Access 2024; arXiv:2304.03047}
}

@inproceedings{wang2024hnr,
  title     = {Lookahead Exploration with Neural Radiance Representation for Continuous Vision-Language Navigation},
  author    = {Wang, Zihan and others},
  booktitle = {Proceedings of the IEEE/CVF Conference on Computer Vision and Pattern Recognition (CVPR)},
  year      = {2024},
  note      = {arXiv:2404.01943}
}

@inproceedings{zhang2024navid,
  title     = {{NaVid}: Video-based {VLM} Plans the Next Step for Vision-and-Language Navigation},
  author    = {Zhang, Jiazhao and others},
  booktitle = {Robotics: Science and Systems (RSS)},
  year      = {2024},
  note      = {arXiv:2402.15852}
}

@inproceedings{zhang2025uninavid,
  title     = {{Uni-NaVid}: A Video-based Vision-Language-Action Model for Unifying Embodied Navigation Tasks},
  author    = {Zhang, Jiazhao and others},
  booktitle = {Robotics: Science and Systems (RSS)},
  year      = {2025},
  note      = {arXiv:2412.06224}
}

@inproceedings{cheng2025navila,
  title     = {{NaVILA}: Legged Robot Vision-Language-Action Model for Navigation},
  author    = {Cheng, An-Chieh and others},
  booktitle = {Robotics: Science and Systems (RSS)},
  year      = {2025},
  note      = {arXiv:2412.04453}
}

@inproceedings{wei2025streamvln,
  title     = {{StreamVLN}: Streaming Vision-and-Language Navigation via {SlowFast} Context Modeling},
  author    = {Wei, Meng and others},
  booktitle = {IEEE International Conference on Robotics and Automation (ICRA)},
  year      = {2026},
  note      = {arXiv:2507.05240}
}

@inproceedings{zhang2025navfom,
  title     = {Embodied Navigation Foundation Model},
  author    = {Zhang, Jiazhao and others},
  booktitle = {International Conference on Learning Representations (ICLR)},
  year      = {2026},
  note      = {arXiv:2509.12129}
}

@inproceedings{dualvln2026,
  title     = {Ground Slow, Move Fast: A Dual-System Foundation Model for Generalizable Vision-and-Language Navigation},
  author    = {Wei, Meng and others},
  booktitle = {International Conference on Learning Representations (ICLR)},
  year      = {2026},
  note      = {arXiv:2512.08186}
}

@inproceedings{correctnav2025,
  title     = {{CorrectNav}: Self-Correction Flywheel Empowers Vision-Language-Action Navigation Model},
  author    = {Yu, Zhuoyuan and Long, Yuxing and others},
  booktitle = {Proceedings of the AAAI Conference on Artificial Intelligence (AAAI)},
  year      = {2026},
  note      = {arXiv:2508.10416}
}

@inproceedings{omninav2026,
  title     = {{OmniNav}: A Unified Framework for Prospective Exploration and Visual-Language Navigation},
  author    = {Xue, Xinda and others},
  booktitle = {International Conference on Learning Representations (ICLR)},
  year      = {2026},
  note      = {arXiv:2509.25687}
}

@article{zhou2026navgpt3,
  title   = {{NavGPT-3}: Harnessing Context in a Hierarchical Navigation Runtime},
  author  = {Zhou, Gengze and Hong, Yicong and Zhang, Jiazhao and Zhao, Xunyi and Zhou, Jian and Lei, Zixing and Wang, Zun and Zhao, Chongyang and Chen, Xionghui and Gould, Stephen and van den Hengel, Anton and Wu, Qi},
  journal = {arXiv preprint arXiv:2610.10787},
  year    = {2026}
}

@article{wang2026lightnav0,
  title   = {{LightNav-0}: Eliciting {VLM} Spatial Intelligence for Generalist Embodied Navigation},
  author  = {Wang, Shaoan and Luo, Aocheng and Huang, Fei and Xu, Jingyi and Wang, Xiaoyang and Wang, Yueyu and Ma, Qianli and Yang, Fan and Mei, Ran and Wei, Jia and Hu, Jiangpeng and Liu, Xuhao and Chen, Hongming and Shao, Yuanbin and Lin, Yiyang and Li, Ziliang and Pan, Liang and Liu, Xinhang and Ma, Yuntao and Fan, Tingxiang},
  journal = {arXiv preprint arXiv:2608.30935},
  year    = {2026}
}

@misc{lightorigins2026lightnav05,
  title        = {{LightNav-0.5}: Scaling {Real2Sim2Real} with Code as World, Toward General Navigation in the Wild},
  author       = {{Light Origins}},
  year         = {2026},
  month        = dec,
  howpublished = {\url{https://www.lightorigins.com/en/blog/lightnav-0.5}},
  note         = {Technical release and open weights at \url{https://github.com/lightorigins/LightNav-0.5}}
}

@inproceedings{zhou2024navgpt,
  title     = {{NavGPT}: Explicit Reasoning in Vision-and-Language Navigation with Large Language Models},
  author    = {Zhou, Gengze and Hong, Yicong and Wu, Qi},
  booktitle = {Proceedings of the AAAI Conference on Artificial Intelligence (AAAI)},
  year      = {2024},
  note      = {arXiv:2305.16986}
}

@inproceedings{long2024discussnav,
  title     = {Discuss Before Moving: Visual Language Navigation via Multi-expert Discussions},
  author    = {Long, Yuxing and Li, Xiaoqi and Cai, Wenzhe and Dong, Hao},
  booktitle = {IEEE International Conference on Robotics and Automation (ICRA)},
  year      = {2024},
  note      = {arXiv:2309.11382}
}

@inproceedings{chen2024mapgpt,
  title     = {{MapGPT}: Map-Guided Prompting with Adaptive Path Planning for Vision-and-Language Navigation},
  author    = {Chen, Jiaqi and others},
  booktitle = {Proceedings of the Annual Meeting of the Association for Computational Linguistics (ACL)},
  year      = {2024},
  note      = {arXiv:2401.07314}
}

@inproceedings{zhou2024navgpt2,
  title     = {{NavGPT-2}: Unleashing Navigational Reasoning Capability for Large Vision-Language Models},
  author    = {Zhou, Gengze and others},
  booktitle = {European Conference on Computer Vision (ECCV)},
  year      = {2024},
  note      = {arXiv:2407.12366}
}

@inproceedings{long2024instructnav,
  title     = {{InstructNav}: Zero-shot System for Generic Instruction Navigation in Unexplored Environment},
  author    = {Long, Yuxing and others},
  booktitle = {Conference on Robot Learning (CoRL)},
  volume    = {270},
  year      = {2024},
  note      = {PMLR 2025; arXiv:2406.04882}
}

@inproceedings{chen2025aoplanner,
  title     = {Affordances-Oriented Planning using Foundation Models for Continuous Vision-Language Navigation},
  author    = {Chen, Jiaqi and others},
  booktitle = {Proceedings of the AAAI Conference on Artificial Intelligence (AAAI)},
  year      = {2025},
  note      = {arXiv:2407.05890}
}

@article{wang2026arbitervln,
  title   = {{ArbiterVLN}: Bounded Test-Time Arbitration for Vision-and-Language Navigation},
  author  = {Wang, Haoyu and He, Haitao and Meng, Qinggang},
  journal = {arXiv preprint arXiv:2612.01567},
  year    = {2026}
}

@inproceedings{doersch2023tapir,
  title     = {{TAPIR}: Tracking Any Point with Per-Frame Initialization and Temporal Refinement},
  author    = {Doersch, Carl and others},
  booktitle = {Proceedings of the IEEE/CVF International Conference on Computer Vision (ICCV)},
  year      = {2023},
  note      = {arXiv:2306.08637}
}

@inproceedings{karaev2024cotracker,
  title     = {{CoTracker}: It is Better to Track Together},
  author    = {Karaev, Nikita and others},
  booktitle = {European Conference on Computer Vision (ECCV)},
  year      = {2024},
  note      = {arXiv:2307.07635}
}

@inproceedings{nasiriany2024pivot,
  title     = {{PIVOT}: Iterative Visual Prompting Elicits Actionable Knowledge for {VLMs}},
  author    = {Nasiriany, Soroush and others},
  booktitle = {Proceedings of the International Conference on Machine Learning (ICML)},
  year      = {2024},
  note      = {arXiv:2402.07872}
}

@inproceedings{deitke2025molmo,
  title     = {{Molmo} and {PixMo}: Open Weights and Open Data for State-of-the-Art Vision-Language Models},
  author    = {Deitke, Matt and others},
  booktitle = {Proceedings of the IEEE/CVF Conference on Computer Vision and Pattern Recognition (CVPR)},
  year      = {2025},
  note      = {arXiv:2409.17146}
}

@inproceedings{bharadhwaj2024track2act,
  title     = {{Track2Act}: Predicting Point Tracks from Internet Videos enables Generalizable Robot Manipulation},
  author    = {Bharadhwaj, Homanga and Mottaghi, Roozbeh and Gupta, Abhinav and Tulsiani, Shubham},
  booktitle = {European Conference on Computer Vision (ECCV)},
  year      = {2024},
  note      = {arXiv:2405.01527}
}

@inproceedings{xu2024im2flow2act,
  title     = {Flow as the Cross-Domain Manipulation Interface},
  author    = {Xu, Mengda and others},
  booktitle = {Conference on Robot Learning (CoRL)},
  volume    = {270},
  year      = {2024},
  note      = {PMLR 2025; arXiv:2407.15208}
}

@inproceedings{zheng2024tracevla,
  title     = {{TraceVLA}: Visual Trace Prompting Enhances Spatial-Temporal Awareness for Generalist Robotic Policies},
  author    = {Zheng, Ruijie and others},
  booktitle = {International Conference on Learning Representations (ICLR)},
  year      = {2025},
  note      = {arXiv:2412.10345}
}

@inproceedings{shah2023vint,
  title     = {{ViNT}: A Foundation Model for Visual Navigation},
  author    = {Shah, Dhruv and others},
  booktitle = {Conference on Robot Learning (CoRL)},
  year      = {2023},
  note      = {arXiv:2306.14846}
}

@inproceedings{sridhar2024nomad,
  title     = {{NoMaD}: Goal Masked Diffusion Policies for Navigation and Exploration},
  author    = {Sridhar, Ajay and others},
  booktitle = {IEEE International Conference on Robotics and Automation (ICRA)},
  year      = {2024},
  note      = {arXiv:2310.07896}
}

@article{cai2025navdp,
  title   = {{NavDP}: Learning Sim-to-Real Navigation Diffusion Policy with Privileged Information Guidance},
  author  = {Cai, Wenzhe and others},
  journal = {arXiv preprint arXiv:2505.08712},
  year    = {2025}
}

@inproceedings{yuan2025embodiedr1,
  title     = {{Embodied-R1}: Reinforced Embodied Reasoning for General Robotic Manipulation},
  author    = {Yuan, Yifu and others},
  booktitle = {International Conference on Learning Representations (ICLR)},
  year      = {2026},
  note      = {arXiv:2508.13998}
}

@article{shao2024deepseekmath,
  title   = {{DeepSeekMath}: Pushing the Limits of Mathematical Reasoning in Open Language Models},
  author  = {Shao, Zhihong and others},
  journal = {arXiv preprint arXiv:2402.03300},
  year    = {2024}
}

@article{deepseek2025r1,
  title   = {{DeepSeek-R1}: Incentivizing Reasoning Capability in {LLMs} via Reinforcement Learning},
  author  = {{DeepSeek-AI}},
  journal = {arXiv preprint arXiv:2501.12948},
  year    = {2025}
}

@inproceedings{yu2025dapo,
  title     = {{DAPO}: An Open-Source {LLM} Reinforcement Learning System at Scale},
  author    = {Yu, Qiying and others},
  booktitle = {Advances in Neural Information Processing Systems (NeurIPS)},
  year      = {2025},
  note      = {arXiv:2503.14476}
}

@inproceedings{liu2025drgrpo,
  title     = {Understanding {R1}-Zero-Like Training: A Critical Perspective},
  author    = {Liu, Zichen and others},
  booktitle = {Conference on Language Modeling (COLM)},
  year      = {2025},
  note      = {arXiv:2503.20783}
}

@article{wang2025ragen,
  title   = {{RAGEN}: Understanding Self-Evolution in {LLM} Agents via Multi-Turn Reinforcement Learning},
  author  = {Wang, Zihan and others},
  journal = {arXiv preprint arXiv:2504.20073},
  year    = {2025}
}

@article{shen2025vlmr1,
  title   = {{VLM-R1}: A Stable and Generalizable {R1}-style Large Vision-Language Model},
  author  = {Shen, Haozhan and others},
  journal = {arXiv preprint arXiv:2504.07615},
  year    = {2025}
}

@inproceedings{guo2025irevla,
  title     = {Improving Vision-Language-Action Model with Online Reinforcement Learning},
  author    = {Guo, Yanjiang and others},
  booktitle = {IEEE International Conference on Robotics and Automation (ICRA)},
  year      = {2025},
  note      = {arXiv:2501.16664}
}

@inproceedings{li2025simplevlarl,
  title     = {{SimpleVLA-RL}: Scaling {VLA} Training via Reinforcement Learning},
  author    = {Li, Haozhan and others},
  booktitle = {International Conference on Learning Representations (ICLR)},
  year      = {2026},
  note      = {arXiv:2509.09674}
}

@article{qi2025vlnr1,
  title   = {{VLN-R1}: Vision-Language Navigation via Reinforcement Fine-Tuning},
  author  = {Qi, Zhangyang and others},
  journal = {arXiv preprint arXiv:2506.17221},
  year    = {2025}
}

@article{liu2025navr1,
  title   = {{Nav-R1}: Reasoning and Navigation in Embodied Scenes},
  author  = {Liu, Qingxiang and Huang, Ting and Zhang, Zeyu and Tang, Hao},
  journal = {arXiv preprint arXiv:2509.10884},
  year    = {2025}
}

@article{etpr1_2025,
  title   = {{ETP-R1}: Evolving Topological Planning with Reinforcement Fine-tuning for Vision-Language Navigation in Continuous Environments},
  author  = {Ye, Shuhao and Mao, Sitong and Cui, Yuxiang and Yu, Xuan and Zhai, Shichao and Chen, Wen and Zhou, Shunbo and Xiong, Rong and Wang, Yue},
  journal = {arXiv preprint arXiv:2512.20940},
  year    = {2025}
}

@inproceedings{jopvln2026,
  title     = {{JOP-VLN}: Joint On-and-Off Policy Learning for Vision-and-Language Navigation},
  author    = {He, Qingrong and Zhao, Lin and Zheng, Kevin and Lin, Liang},
  booktitle = {IEEE/RSJ International Conference on Intelligent Robots and Systems (IROS)},
  pages     = {14828--14835},
  year      = {2026},
  doi       = {10.1109/IROS61738.2026.11777571},
  note      = {arXiv:2607.13461}
}

@article{chu2026openrua,
  title   = {{OpenRUA}: Robot-Use Agents Are Zero-Shot Visuomotor Policies},
  author  = {Chu, Zhaoyang and Barr, Earl T. and Le Goues, Claire and O'Hearn, Peter and Harman, Mark and Sarro, Federica and Ye, He},
  journal = {arXiv preprint arXiv:2610.02459},
  year    = {2026}
}

@article{tang2026pear,
  title   = {Training Reasoning Models in Simulation to Natively Use Real Robots},
  author  = {Tang, Jiaming and Zhang, Zhuoyang and Guo, Junxian and Zhao, Fangzhou and Zhao, Yilong and Li, Zekai and Li, Xingyang and Zhao, Yuyang and Bian, Song and Liu, Zhijian and Han, Song},
  journal = {arXiv preprint arXiv:2611.18562},
  year    = {2026}
}

@article{yuan2026unirobotagent,
  title   = {Democratizing Robot-Use Agents: A Unified Harness with Open Models},
  author  = {Yuan, Jiarui and Zuo, Yuxin and Huang, Xiaoyu and Zhang, Wenbo and Park, Kwanyoung and Yang, Junlin and Zhang, Tianxiang and Chen, Ruoqu and Ouyang, Yutao and He, Bingxiang and Lv, Xingtai and Wu, Hongjin and Liu, Jiajun and Zhao, Jiahao and Luo, Tianwei and Li, Haozhan and Qian, Cheng and Ge, Jiaxin and Gao, Huan-ang and Yang, Kaisen and Deng, Jiaqi and Xu, Qixin and Huang, Siqiao and Zhou, Bowen and Xu, Mengdi and Liu, Zhiyuan and Abbeel, Pieter and Ding, Ning},
  journal = {arXiv preprint arXiv:2611.01560},
  year    = {2026}
}

@article{guo2026fastrua,
  title   = {{Fast-RUA}: Post-Training a Real-Time Robot-Use Agent},
  author  = {Guo, Yanjiang and Yan, Haodong and Zhong, Zhide and Ban, Tun and Gao, Jingyue and Ji, Xiang and Liu, Chenxin and Liu, Yichen and Lu, Qingzhou and Ma, Yibo and Shi, Chengming and Yang, Qingyuan and Yuan, Puzhen and Zhou, Shunkai and Zhu, Xiang and Li, Haoang and Chen, Jianyu},
  journal = {arXiv preprint arXiv:2612.06021},
  year    = {2026}
}

@article{song2026mobilerua,
  title   = {{MobileRUA}: An Agent Framework for Household Mobile Manipulation},
  author  = {Song, Zetian and Wang, Yijin and Yu, Qize and Chen, Yue and He, Minghua and Song, Wenxuan and Chen, Hongming and Qin, Yan and Fan, Lianrui and Tang, Haocheng and Niu, Lihui and Huang, Shiyu and Li, Haoang and Luo, Ping and Zhang, Jiaqi and Ma, Siwei and Gao, Wen},
  journal = {arXiv preprint arXiv:2612.14377},
  year    = {2026}
}

@article{qian2026specrua,
  title   = {{SpecRUA}: Speculative Robot-Use Agents},
  author  = {Qian, Yu-Yang and Xie, Xinghao and Yang, Yuanbo and Hu, Lanxiang and Duan, Shaoxiong and Zhang, Hao and Zhao, Peng},
  journal = {arXiv preprint arXiv:2612.14929},
  year    = {2026}
}

@article{zhan2026unifiedrua,
  title   = {{Unified-RUA}: Unifying Multimodal Reasoning and Continuous Trajectory Generation in a Robot-Use Agent},
  author  = {Zhan, Dijia and Li, Zhuo and Yang, Songhua and Xu, Xuemiao and Tang, Jie},
  journal = {arXiv preprint arXiv:2612.16356},
  year    = {2026}
}

@article{li2026agenticnav,
  title   = {{AgenticNav}: Zero-Shot Vision-and-Language Navigation as a Tool-Calling Harness},
  author  = {Li, Yijian and Li, Changze and Shi, Hantian and Luo, Jiaying and Cai, Jiyuan and Yang, Ming and Qin, Tong},
  journal = {arXiv preprint arXiv:2606.10577},
  year    = {2026}
}

@article{lange2025arna,
  title   = {{ARNA}: General-Purpose Robotic Navigation via LVLM-Orchestrated Perception, Reasoning, and Acting},
  author  = {Lange, Bernard and Yildiz, Anil and Arief, Mansur and Khattak, Shehryar and Kochenderfer, Mykel and Georgakis, Georgios},
  journal = {arXiv preprint arXiv:2506.17462},
  year    = {2025}
}

@article{liu2026hamvln,
  title   = {{HAM-VLN}: Harnessing Hierarchical Agentic Memory for Zero-Shot Vision-and-Language Navigation},
  author  = {Liu, An and Liu, Bingxi and Ding, Hongyu and Jiang, Yixuan and Chen, Yaran and Tang, Fulin and Leng, Cong and Zhang, Hong and Cheng, Jian},
  journal = {arXiv preprint arXiv:2607.29600},
  year    = {2026}
}

@article{chen2026harnessvln,
  title   = {{HarnessVLN}: Unifying Training-Free Embodied Navigation through an Agent Harness},
  author  = {Chen, Yang and Che, Lirong and Huang, Zhenyu and Fu, Wenbo and Wang, Chuang and Cao, Xu and Liu, Daqi and Yang, Yuzhe and Su, Jian and Guo, Lan-Zhe},
  journal = {arXiv preprint arXiv:2609.15195},
  year    = {2026}
}

@article{wang2026scoutnav,
  title   = {{ScoutNav}: Look-Act Decoupling for Cost-Efficient Agentic Vision-and-Language Navigation},
  author  = {Wang, Bin and Xin, Zihao and Chen, Tuo and Luo, Weihao and Hu, Lianyu and Cong, Runmin and Li, Wentong and Zhang, Wei and Jiang, Xudong},
  journal = {arXiv preprint arXiv:2611.41535},
  year    = {2026}
}

@article{zhang2026agenticjevnav,
  title   = {{AgenticJevNav}: Agentic Object Search and Navigation via Event-Driven Verification},
  author  = {Zhang, Shuning and Zhang, Shuli and Wang, Yunheng and Lu, Wei and Zhang, Jiaxi and Kang, Yihang and Wang, Tao and Chen, Xiangyu and Feng, Yixiao and Sheng, Kai and Xu, Renjing},
  journal = {arXiv preprint arXiv:2611.19912},
  year    = {2026}
}

@article{xiao2026tern,
  title   = {{TERN}: Training-Free, Interaction-Efficient Reasoning and Execution for Agentic Navigation},
  author  = {Xiao, Yuhan and Zhou, Kangjie and Shi, Chenghao and Zhang, Hui and Cheng, Changxi and Wang, Zhaosheng and Shan, Wei and Yao, Maoqing and Lu, Huimin},
  journal = {arXiv preprint arXiv:2612.18284},
  year    = {2026}
}

@article{yang2026loopvln,
  title   = {{LoopVLN}: A Dual-Brain Harness Coupling Reasoning and {VLA} Execution Loops for Agentic Vision-and-Language Navigation},
  author  = {Yang, Ning and He, Ziheng and Yang, Jianhua and Yang, Jiabing and Ma, Qisen and Wang, Bing and Liu, Jing and Liu, Nianfeng and Huang, Yan},
  journal = {arXiv preprint arXiv:2612.08956},
  year    = {2026}
}

@article{wang2026reflectvln,
  title   = {{ReflectVLN}: Training Vision-Language Navigation Agents with Reflective Reasoning},
  author  = {Wang, Jiahang and Yang, Yirong and Zhu, Yanqing and Luo, Minghua and Xie, Shichao and Liu, Fei and Xu, Mu},
  journal = {arXiv preprint arXiv:2607.12680},
  year    = {2026}
}

@inproceedings{guo2026awarevln,
  title     = {{AwareVLN}: Reasoning with Self-Awareness for Vision-Language Navigation},
  author    = {Guo, Wenxuan and Xu, Xiuwei and Liu, Yichen and Li, Xiangyu and Yin, Hang and Chen, Huangxing and Zheng, Wenzhao and Feng, Jianjiang and Zhou, Jie and Lu, Jiwen},
  booktitle = {Proceedings of the IEEE/CVF Conference on Computer Vision and Pattern Recognition (CVPR)},
  year      = {2026},
  note      = {arXiv:2605.22816}
}

@article{zhang2025activevln,
  title   = {{ActiveVLN}: Towards Active Exploration via Multi-Turn {RL} in Vision-and-Language Navigation},
  author  = {Zhang, Zekai and Zhu, Weiye and Pan, Hewei and Wang, Xiangchen and Xu, Rongtao and Sun, Xing and Zheng, Feng},
  journal = {arXiv preprint arXiv:2509.12618},
  year    = {2025}
}

@article{xin2026agentvln,
  title   = {{AgentVLN}: Towards Agentic Vision-and-Language Navigation},
  author  = {Xin, Zihao and Li, Wentong and Jiang, Yixuan and Huang, Ziyuan and Wang, Bin and Li, Piji and Zhu, Jianke and Qin, Jie and Huang, Shengjun},
  journal = {arXiv preprint arXiv:2603.17670},
  year    = {2026}
}

@article{yu2023conavgpt,
  title   = {{Co-NavGPT}: Multi-Robot Cooperative Visual Semantic Navigation using Large Language Models},
  author  = {Yu, Bangguo and Kasaei, Hamidreza and Cao, Ming},
  journal = {arXiv preprint arXiv:2310.07937},
  year    = {2023}
}

@article{lin2025navcot,
  title   = {{NavCoT}: Boosting {LLM}-Based Vision-and-Language Navigation via Learning Disentangled Reasoning},
  author  = {Lin, Bingqian and Nie, Yunshuang and Wei, Ziming and Chen, Jiaqi and Ma, Shikui and Han, Jianhua and Xu, Hang and Chang, Xiaojun and Liang, Xiaodan},
  journal = {IEEE Transactions on Pattern Analysis and Machine Intelligence (TPAMI)},
  year    = {2025},
  note    = {arXiv:2403.07376}
}

@article{zhan2024mcgpt,
  title   = {{MC-GPT}: Empowering Vision-and-Language Navigation with Memory Map and Reasoning Chains},
  author  = {Zhan, Zhaohuan and Yu, Lisha and Yu, Sijie and Tan, Guang},
  journal = {arXiv preprint arXiv:2405.10620},
  year    = {2024}
}

@article{yuan2025opennav,
  title   = {{OpenNav}: Open-World Navigation with Multimodal Large Language Models},
  author  = {Yuan, Mingfeng and Wang, Letian and Waslander, Steven L.},
  journal = {arXiv preprint arXiv:2507.18033},
  year    = {2025}
}

@article{qwen2026robotnav,
  title   = {{Qwen-RobotNav} Technical Report: A Scalable Navigation Model Designed for an Agentic Navigation System},
  author  = {Zhang, Jiazhao and Zhou, Gengze and Yin, Hale and Huang, Yiyang and Lei, Zixing and Peng, Qihang and Yuan, Haoqi and Zhang, Jie and Guo, Xudong and Chen, Xiaoyue and others},
  journal = {arXiv preprint arXiv:2606.18112},
  year    = {2026}
}

@article{zheng2025efficientvln,
  title   = {{Efficient-VLN}: A Simple yet Strong Baseline for Efficient Vision-Language Navigation},
  author  = {Zheng, Duo and Huang, Shijia and Li, Yanyang and Wang, Liwei},
  journal = {arXiv preprint arXiv:2512.10310},
  year    = {2025},
  note    = {v2 revised June 2026}
}

@inproceedings{zhang2025mapnav,
  title     = {{MapNav}: A Novel Memory Representation via Annotated Semantic Maps for {VLM}-based Vision-and-Language Navigation},
  author    = {Zhang, Lingfeng and Hao, Xiaoshuai and Xu, Qinwen and Zhang, Qiang and Zhang, Xinyao and Wang, Pengwei and Zhang, Jing and Wang, Zhongyuan and Zhang, Shanghang and Xu, Renjing},
  booktitle = {Proceedings of the 63rd Annual Meeting of the Association for Computational Linguistics (Volume 1: Long Papers)},
  pages     = {13032--13056},
  year      = {2025},
  note      = {arXiv:2502.13451}
}

@article{yang2025spatially,
  title   = {Spatially-Enhanced Recurrent Memory for Long-Range Mapless Navigation via End-to-End Reinforcement Learning},
  author  = {Yang, Fan and Frivik, Per and Hoeller, David and Wang, Chen and Cadena, Cesar and Hutter, Marco},
  journal = {arXiv preprint arXiv:2506.05997},
  year    = {2025}
}

@inproceedings{zeng2025janusvln,
  title     = {{JanusVLN}: Decoupling Semantics and Spatiality with Dual Implicit Memory for Vision-Language Navigation},
  author    = {Zeng, Shuang and Qi, Dekang and Chang, Xinyuan and Xiong, Feng and Xie, Shichao and Wu, Xiaolong and Liang, Shiyi and Xu, Mu and Wei, Xing},
  booktitle = {International Conference on Learning Representations (ICLR)},
  year      = {2026},
  note      = {arXiv:2509.22548}
}

@article{huang2026xnav,
  title   = {{X-Nav} Technical Report: Real-World Long-Horizon Indoor-to-Outdoor Navigation on a Humanoid Robot},
  author  = {Huang, Jiaxin and Lin, Chengxing and Luo, Xiaoyu and Chen, Sirui and Guo, Jingyu and Li, Aolin and Chen, Kairui and Zhen, Rui and Wen, Cheng and Gu, Kerui and Wang, Shunyao and Peng, Zhihui and Huang, Shaoli},
  journal = {arXiv preprint arXiv:2611.17598},
  year    = {2026}
}

@article{majumdar2026robostral,
  title   = {{Robostral Navigate}},
  author  = {Majumdar, Arjun and Sooriyarachchi, Avinash and Tibi, Benjamin and Bamford, Chris and Chane-Sane, Elliot and Lample, Guillaume and Chandu, Khyathi Raghavi and Ho Fuh, Ludovic and Poir{\'e}e, Mathieu and Duchenne, Olivier and Millner, Rosalie and Mishra, Srijan and Cachet, Th{\'e}o and Chabal, Thomas and others},
  journal = {arXiv preprint arXiv:2607.20785},
  year    = {2026}
}

@inproceedings{wu2024voronav,
  title     = {{VoroNav}: Voronoi-based Zero-shot Object Navigation with Large Language Model},
  author    = {Wu, Pengying and Mu, Yao and Wu, Bingxian and Hou, Yi and Ma, Ji and Zhang, Shanghang and Liu, Chang},
  booktitle = {Proceedings of the International Conference on Machine Learning (ICML)},
  volume    = {235},
  pages     = {53757--53775},
  year      = {2024},
  note      = {arXiv:2401.02695}
}

@inproceedings{yokoyama2024vlfm,
  title     = {{VLFM}: Vision-Language Frontier Maps for Zero-Shot Semantic Navigation},
  author    = {Yokoyama, Naoki and Ha, Sehoon and Batra, Dhruv and Wang, Jiuguang and Bucher, Bernadette},
  booktitle = {IEEE International Conference on Robotics and Automation (ICRA)},
  year      = {2024},
  note      = {arXiv:2312.03275}
}

@inproceedings{kuang2024openfmnav,
  title     = {{OpenFMNav}: Towards Open-Set Zero-Shot Object Navigation via Vision-Language Foundation Models},
  author    = {Kuang, Yuxuan and Lin, Hai and Jiang, Meng},
  booktitle = {Findings of the Association for Computational Linguistics: NAACL 2024},
  pages     = {338--351},
  year      = {2024},
  note      = {arXiv:2402.10670}
}

@inproceedings{yin2024sgnav,
  title     = {{SG-Nav}: Online {3D} Scene Graph Prompting for {LLM}-based Zero-shot Object Navigation},
  author    = {Yin, Hang and Xu, Xiuwei and Wu, Zhenyu and Zhou, Jie and Lu, Jiwen},
  booktitle = {Advances in Neural Information Processing Systems (NeurIPS)},
  volume    = {37},
  pages     = {5285--5307},
  year      = {2024},
  note      = {arXiv:2410.08189}
}

@inproceedings{nie2025wmnav,
  title     = {{WMNav}: Integrating Vision-Language Models into World Models for Object Goal Navigation},
  author    = {Nie, Dujun and Guo, Xianda and Duan, Yiqun and Zhang, Ruijun and Chen, Long},
  booktitle = {IEEE/RSJ International Conference on Intelligent Robots and Systems (IROS)},
  pages     = {2392--2399},
  year      = {2025},
  doi       = {10.1109/IROS60139.2025.11246684},
  note      = {arXiv:2503.02247}
}

@article{ding2025lavira,
  title   = {{LaViRA}: Language-Vision-Robot Actions Translation for Zero-Shot Vision Language Navigation in Continuous Environments},
  author  = {Ding, Hongyu and Xu, Ziming and Fang, Yudong and Wu, You and Chen, Zixuan and Shi, Jieqi and Huo, Jing and Zhang, Yifan and Gao, Yang},
  journal = {arXiv preprint arXiv:2510.19655},
  year    = {2025}
}

@article{ding2026unilavira,
  title   = {{Uni-LaViRA}: Language-Vision-Robot Actions Translation for Unified Embodied Navigation},
  author  = {Ding, Hongyu and Zhang, Sizhuo and Xu, Ziming and Guo, Jinwen and Liu, Hongxiu and Cheng, Xingzhi and Chen, Zixuan and Qi, Haifei and Wang, Duo and Xu, Hao and Shi, Jieqi and Zhang, Yifan and Huo, Jing and Cheng, Jian and Gao, Yang and Luo, Jiebo},
  journal = {arXiv preprint arXiv:2605.27582},
  year    = {2026}
}

@article{zhou2026mip,
  title   = {Embodied Agents Take Control: Minimal-Interface Zero-Shot Agents Rival Industrial-Scale Policies in Vision-and-Language Navigation},
  author  = {Zhou, Jian and Zhao, Xunyi and Zhou, Gengze and Li, Zerui and Lin, Sihao and Liu, Jiajun and Wu, Qi},
  journal = {arXiv preprint arXiv:2607.26148},
  year    = {2026}
}

@article{zhang2026supernav,
  title   = {{SuperNav}: An Agentic Navigation System for Any Task in Any Scene},
  author  = {Zhang, Jinkai and Xu, Jingyi and Yu, Yuanhong and Guo, Jiarui and Hu, Ruizhen and Bao, Hujun and Zhou, Xiaowei and Peng, Sida},
  journal = {arXiv preprint arXiv:2610.12126},
  year    = {2026}
}
}

\clearpage
\appendix
\section{Long-Horizon Navigation in Reconstructed Environments}
\label{app:reconstructed_demos}

\Cref{fig:reconstructed_demos,fig:reconstructed_routes} visualize six zero-shot long-horizon replays in Isaac Sim using photorealistic reconstructed real-world scenes, summarized in \Cref{tab:reconstructed_routes}.
In each rollout, the frozen 9B VLM receives four RGB views rendered from the reconstructed scenes and issues \tool{delegate} clicks in normalized $[0, 1000]$ pixel coordinates.
The harness projects each pixel using depth from the aligned collision mesh, and the continuous-velocity SRU controller tracks the local 3D goal using forward depth and odometry.
Neither the VLM weights nor the harness interface is modified or retrained for any scene.

\begingroup
\setlength{\intextsep}{4pt}
\begin{figure}[H]
  \centering
  \includegraphics[width=\linewidth]{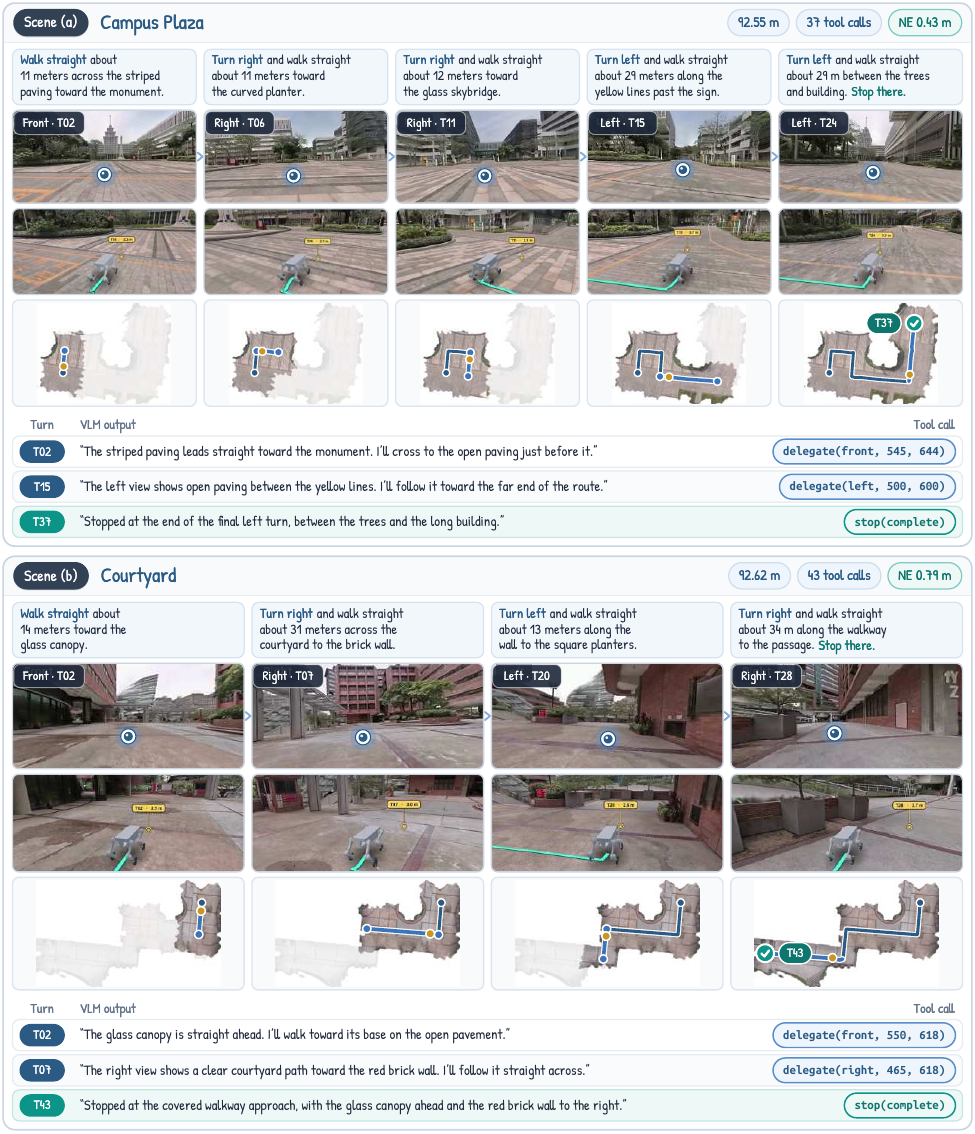}\par
  \captionsetup{font=small}
  \caption{\textbf{Zero-shot rollouts with VLM outputs and tool calls.} Blue dots mark \tool{delegate} clicks in normalized $[0,1000]$ coordinates, and local maps mark earlier path in navy, current segment in blue, and stop in teal.}
  \label{fig:reconstructed_demos}
\end{figure}
\endgroup

\clearpage
\begingroup
\setlength{\intextsep}{0pt}
\begin{figure}[H]
  \centering
  \includegraphics[width=\linewidth]{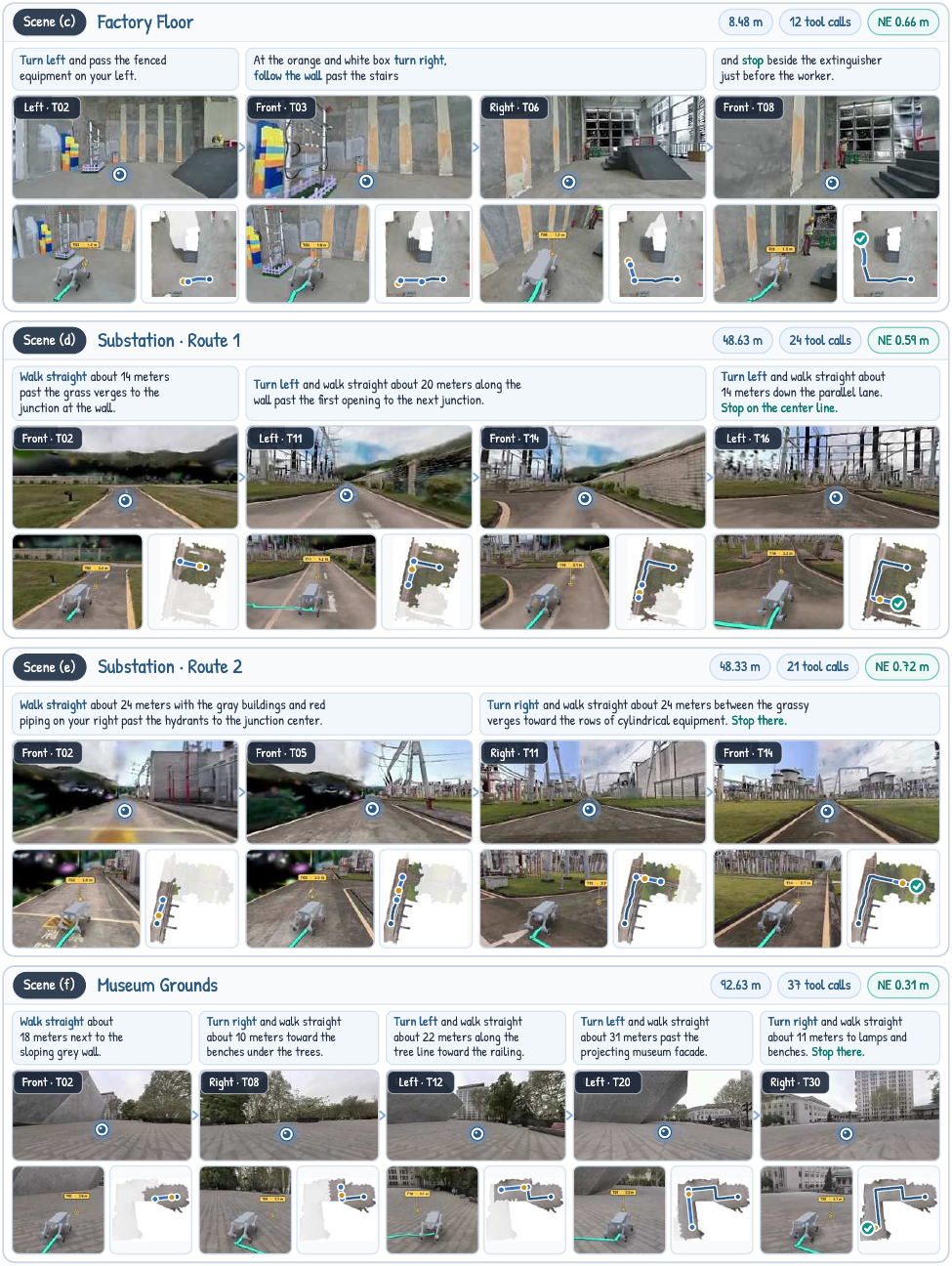}\par
  \captionsetup{font=small}
  \caption{\textbf{Four additional zero-shot routes in reconstructed environments.} Each instruction segment aligns with its camera views, chase view, and local top-down map.}
  \label{fig:reconstructed_routes}
\end{figure}
\endgroup

\clearpage
\section{Tool Format and Prompts}
\label{app:schemas}

\Cref{tab:tool_schema} summarizes the tool call arguments exposed by our embodied navigation harness.
\tool{delegate} accepts integer pixel coordinates normalized to $[0, 1000]$.

\begin{table}[H]
  \centering
  \caption{\textbf{Tool argument summary for the embodied navigation harness.} Shared across simulation evaluation and real-world deployment.}
  \label{tab:tool_schema}
  \scriptsize
  \setlength{\tabcolsep}{3.8pt}
  \renewcommand{\arraystretch}{1.12}
  \begin{tabularx}{\linewidth}{>{\bfseries\raggedright\arraybackslash}p{2.2cm} >{\raggedright\arraybackslash}p{4.4cm} >{\raggedright\arraybackslash}X}
    \toprule
    Tool Name & Arguments and Constraints & Description \\
    \midrule
    \tool{update\_plan} & \texttt{steps} array of \texttt{\{text, status\}} where \texttt{status} $\in$ \texttt{\{pending, in\_progress, completed\}} & Stores a short sub-task list. \\
    \tool{observe} & \texttt{views} unique array from \texttt{front, right, back, left} & Captures requested RGB views when needed; Turn~1 attaches all four views. \\
    \tool{delegate} & \texttt{view} enum[4], \texttt{point} integer pair in $[0,1000]$ & Sends a 2D floor pixel click to the frozen point-goal controller and returns execution status, relative height signal, and fresh RGB views. \\
    \addlinespace[1.5pt]
    \tool{observe\_map} & Empty object \texttt{\{\}} & Renders a top-down local map of visited poses on the current floor with persistent node labels. \\
    \tool{tag\_node} & \texttt{label} short string & Attaches a persistent label to the current topology node for recall on future map views. \\
    \tool{retrace} & \texttt{node\_id} non-negative integer & Walks back along recorded odometry poses to a visited node. \\
    \tool{stop} & \texttt{status} $\in$ \texttt{\{complete, abort\}}, \texttt{reason} short string & Concludes the episode with a brief visual reason. \\
    \bottomrule
  \end{tabularx}
\end{table}

\paragraph{System prompt design.}
The prompt defines the robot's role, four-camera layout with \texttt{front}, \texttt{right}, \texttt{back}, and \texttt{left} views, tool descriptions, and reliance on onboard observations alone.
Brief reasoning precedes each structured tool call to maintain a consistent multi-turn protocol.

\section{Spatial Harness Design}
\label{app:spatial}

\Cref{tab:modality_disclosure} summarizes the information channels accessible during ARGR collection, evaluation scoring, planning, and local control.

\begin{table}[H]
  \centering
  \caption{\textbf{Modality and information-flow matrix.} Information channels exposed to collection, evaluation, the VLM, and local controllers.}
  \label{tab:modality_disclosure}
  \scriptsize
  \setlength{\tabcolsep}{3.4pt}
  \renewcommand{\arraystretch}{1.12}
  \begin{tabularx}{\linewidth}{>{\bfseries\raggedright\arraybackslash}p{1.9cm} >{\raggedright\arraybackslash}X >{\raggedright\arraybackslash}X >{\raggedright\arraybackslash}X >{\raggedright\arraybackslash}X}
    \toprule
    Channel & ARGR Collection / Label & Evaluator / Reward & VLM-Visible & Controller / Simulator \\
    \midrule
    Perspective RGB &
    Multi-view start and front RGB &
    --- &
    Turn~1 four-view, \tool{observe} when needed, and post-execution RGB views &
    Flow-Critic reads start and live front RGB. SRU uses no RGB. \\
    \addlinespace[2pt]
    Metric Depth &
    Observed rollout depth &
    --- &
    Top-down local map rendered from observed RGB-D and poses &
    Local depth projection of pixel clicks. SRU uses forward depth only. \\
    \addlinespace[2pt]
    Pose, Odometry, Altimetry &
    Simulated trajectory and relative pose &
    Terminal geodesic distance, path length, nDTW &
    Execution status, visited map nodes, and relative height signals &
    Relative odometry only. \tool{retrace} replays recorded poses. \\
    \addlinespace[2pt]
    Goal / Map Priors &
    Short-term ARGR cues, removed before export &
    Goal position, shortest path, binary SR &
    Not accessible &
    Not accessible \\
    \bottomrule
  \end{tabularx}
\end{table}

Top-down local maps keep overlapping corridors visually separated on indoor layouts and display current-floor nodes with persistent \tool{tag\_node} node labels.
Relative vertical displacement from the start pose appears in \tool{delegate} feedback after notable relative height changes to distinguish climbs or descents from flat turns.
Routine movement replies omit full node tables, while the internal odometry graph supports \tool{observe\_map}, stall flags, and \tool{retrace} when needed.

\section{Point-Goal Controller Summary}
\label{app:controllers}

Both simulated point-goal controllers obey the same target-point interface and stay frozen across RUFT, online GRPO, and controller transfer checks.

\paragraph{Flow-Critic RGB-D controller.}
Our default 111M-parameter simulated controller projects each target pixel via onboard depth into a local target frame.
A shared DINOv2-Base backbone~\cite{oquab2024dinov2} fused with depth features and relative odometry feeds a transformer context encoder.
Candidate velocity chunks are generated with Rectified Flow~\cite{liu2023rectified} and ranked by a safety critic~\cite{cai2025navdp} trained offline via asynchronous DAgger~\cite{ross2011dagger}.

\paragraph{SRU pure-depth controller.}
To test controller replacement without retraining the VLM and support onboard deployment, we integrate a 7M recurrent pure-depth policy paired with a small depth encoder.
It consumes forward depth, proprioception, and the projected local 3D target, emitting discrete steps in Habitat simulation and continuous velocity commands in Isaac Sim and on the physical quadruped.

\subsection{SRU Controller Training}
\label{app:sru_training}

We train the discrete-action Habitat SRU controller in three stages:
\begin{enumerate}[leftmargin=1.4em,itemsep=0.2em,topsep=0.25em]
  \item \textbf{Procedural RL in Isaac Lab.} Using the Spatially-Enhanced Recurrent Unit (SRU) architecture~\cite{yang2025spatially}, we train a depth-conditioned local point-goal policy with mirror descent policy optimization (MDPO) on procedural stairs, ramps, narrow passages, and obstacles. The policy outputs four discrete actions: move forward 0.25\,m, turn left or right $15^\circ$, and \textsc{ARRIVE}.
  \item \textbf{Habitat Action-Head Adaptation.} We freeze the backbone and fine-tune only the action head on terrain-balanced R2R-CE training segments (flat, ascending, and descending) to match Habitat camera geometry, $80{\times}80$ depth sampling, and NavMesh collisions.
  \item \textbf{Residual Recovery Branch.} Keeping the Stage~2 policy frozen, we attach a compact residual recovery branch trained on offline recovery data. Its non-negative ReLU outputs add directly to the base action logits before argmax, improving local recovery across complex geometry without retraining the VLM.
\end{enumerate}
The procedure above produces the discrete-action controller used in Habitat; Isaac Sim and quadruped deployment execute the continuous-velocity SRU variant.

\section{Training Setup and H100 Compute}
\label{app:training_details}

\Cref{tab:sft_grpo_hparams} lists the core training hyperparameters for \navrua{} 9B, and \Cref{tab:compute_h100} compares training compute in H100 GPU-hours underlying \Cref{fig:teaser}a.

\begin{table}[H]
  \centering
  \caption{\textbf{Training hyperparameters for \navrua{} 9B.} Core settings for RUFT and online GRPO.}
  \label{tab:sft_grpo_hparams}
  \scriptsize
  \setlength{\tabcolsep}{3.8pt}
  \renewcommand{\arraystretch}{1.12}
  \begin{tabularx}{\linewidth}{>{\bfseries\raggedright\arraybackslash}p{2.7cm} >{\raggedright\arraybackslash}X >{\raggedright\arraybackslash}X}
    \toprule
    Hyperparameter & RUFT & Online Harness-in-the-Loop GRPO \\
    \midrule
    Backbone & \texttt{Qwen3.5-9B} dense & RUFT checkpoint \\
    Trainable Scope & Vision encoder frozen; vision-language adapter and LLM trainable & Point-goal controller frozen \\
    Training Data & 4.3k closed-loop ARGR episodes & R2R/RxR/HM3D online rollout pool \\
    Optimization & Global batch 32, 2 epochs, lr $1.5\times 10^{-5}$ & 120 steps, lr $1.0\times 10^{-6}$, clip $(0.20, 0.28)$, $\beta_{\mathrm{KL}}=0$ \\
    Loss / Reward & Assistant tokens on unassisted turns, short-term cues removed before export & Binary terminal SR, trajectory-equal mean \\
    Compute & \multicolumn{2}{>{\centering\arraybackslash}p{12.8cm}}{\textbf{18 H100 GPU-h} (RUFT, controller, and online GRPO).} \\
    \bottomrule
  \end{tabularx}
\end{table}

\begin{table}[H]
  \centering
  \caption{\textbf{Training compute in H100 GPU-hours.} Converted from reported hardware across cited methods.}
  \label{tab:compute_h100}
  \scriptsize
  \setlength{\tabcolsep}{4.5pt}
  \renewcommand{\arraystretch}{1.10}
  \begin{tabularx}{\linewidth}{>{\raggedright\arraybackslash}X l r r r}
    \toprule
    Method & Source & H100 GPU-h & R2R SR$\uparrow$ & RxR SR$\uparrow$ \\
    \midrule
    NavFoM~\cite{zhang2025navfom} & ICLR'26 & 4,032 & 61.7 & 64.4 \\
    Qwen-RobotNav-8B~\cite{qwen2026robotnav} & arXiv'26 & 2,816 & 72.1 & 76.5 \\
    OmniNav~\cite{omninav2026} & ICLR'26 & 2,184 & 69.5 & 73.6 \\
    Uni-NaVid~\cite{zhang2025uninavid} & RSS'25 & 1,400 & 51.8 & 56.1 \\
    LightNav-0~\cite{wang2026lightnav0} & arXiv'26 & 1,120 & 68.5 & 73.6 \\
    StreamVLN~\cite{wei2025streamvln} & ICRA'26 & 473 & 56.4 & 54.4 \\
    CorrectNav~\cite{correctnav2025} & arXiv'25 & 353 & 65.1 & 69.3 \\
    NaVid~\cite{zhang2024navid} & RSS'24 & 212 & 41.9 & 45.7 \\
    NaVILA~\cite{cheng2025navila} & RSS'25 & 182 & 54.0 & 49.3 \\
    ActiveVLN~\cite{zhang2025activevln} & arXiv'25 & 59 & 50.1 & 50.7 \\
    \midrule
    \rowcolor{NaruaRowTint}\textbf{\navrua{} 9B} & This work & \textbf{18} & \textbf{71.5} & \textbf{73.3} \\
    \bottomrule
  \end{tabularx}
\end{table}

\section{Deployment Setup, Server Latency, and Rollout Trace}
\label{app:realworld}

\paragraph{Hardware deployment interface.}
Our real-world demonstration runs locally onboard a Jetson AGX Thor mounted on a physical quadruped.
The VLM serves a quantized NVFP4 \texttt{Qwen3.5-9B} checkpoint via vLLM under the same harness interface, reading four onboard fisheye views mapped to \texttt{front}, \texttt{right}, \texttt{back}, and \texttt{left}, while the continuous-velocity SRU controller executes target clicks through the locomotion stack.
On long onboard episodes, the harness bounds visual history while retaining the full text log to fit onboard memory.

\paragraph{Server latency protocol.}
In \Cref{fig:scaling_latency}b, \navrua{}'s means come from the 32-episode stratified evaluation at batch size~1 on a single H20 GPU with prefix caching enabled spanning 630 turns: 0.80\,s per VLM turn, 15.8\,s of pure VLM inference per episode, and 23.3\,s full-episode wall-clock time from 744.01\,s total.
LoopVLN, LaViRA, MIP, HarnessVLN, and Uni-LaViRA use exact R2R-CE OpenNav-100 mean wall-clock times from Table~A10 of \citet{yang2026loopvln} under GPT-6.1 Sol with medium reasoning effort and 8 concurrent workers: 89.0\,s for LoopVLN, 805.7\,s for LaViRA~\cite{ding2025lavira}, 1,002.8\,s for MIP~\cite{zhou2026mip}, 1,146.0\,s for HarnessVLN~\cite{chen2026harnessvln}, and 1,246.9\,s for Uni-LaViRA~\cite{ding2026unilavira}.
NavGPT-3 values come from Table~3 of \citet{zhou2026navgpt3}, reporting inference-only means excluding network and harness overhead: 79.1\,s for GPT-6 Astra with VLA and 191.8\,s for Opus 5 with VLA.

\begin{table}[H]
  \centering
  \caption{\textbf{Selected turns from RxR-CE \texttt{val\_unseen} Episode~10747.} Corresponds to the rollout in \Cref{fig:qualitative}a.}
  \label{tab:trace_10747}
  \scriptsize
  \setlength{\tabcolsep}{4.0pt}
  \renewcommand{\arraystretch}{1.12}
  \begin{tabularx}{\linewidth}{c >{\raggedright\arraybackslash}p{4.6cm} >{\raggedright\arraybackslash}X}
    \toprule
    Turn & Tool Call & Closed-Loop Progression \\
    \midrule
    1--2 & \tool{update\_plan}, \tool{delegate(left, [607, 755])} & Initializes sub-task list and turns toward the staircase entrance. \\
    4--7 & \tool{delegate}, 4 moves & Climbs the staircase onto the upper landing. \\
    8 & \tool{tag\_node(``Top of stairs'')} & Attaches a persistent node label to node~5. \\
    10--11, 13 & \tool{delegate}, 3 moves & Passes through the open glass door into the gym. Turn~12 updates plan. \\
    14 & \tool{observe\_map()} & Inspects the top-down local map showing the node label at node~5. \\
    15 & \tool{retrace(6)} & Walks back along recorded odometry poses to node~6 near the gym doorway. \\
    16--18 & \tool{delegate}, 3 moves & Advances down the gym aisle toward the treadmill and notice board. \\
    20 & \tool{stop(complete)} & Stops inside the gym aisle after visually verifying both landmarks. \\
    \bottomrule
  \end{tabularx}
\end{table}

\end{document}